\documentclass[journal]{IEEEtran}

\usepackage{xcolor}
\usepackage{pifont}
\usepackage{graphicx}
\usepackage{amsmath}
\usepackage{amssymb}
\usepackage{cite}
\usepackage{algorithm}
\usepackage{algpseudocode}
\usepackage{comment}
\usepackage{booktabs}

\newtheorem{theorem}{Theorem}
\newtheorem{lemma}[theorem]{Lemma}
\newtheorem{remark}{Remark}

\usepackage[normalem]{ulem}

\newcommand{\Hom}{\mathbf{T}}
\newcommand{\AdT}[1]{{\text{Ad}\T_{#1}}}

\newcommand{\C}{\mathbf{C}}
\newcommand{\Cstar}{\C^\star}
\newcommand{\Jdot}{\dot{\J}}
\newcommand{\cC}{\mathcal{C}}
\newcommand{\cCstar}{\cC^\star}
\newcommand{\V}{\mathbf{V}}
\newcommand{\cCc}{\breve{\cC}}
\newcommand{\Llambda}{\boldsymbol{\Lambda}}
\newcommand{\D}{\mathbf{D}}

\newcommand{\F}{\mathbf{F}}

\newcommand{\cM}{\mathcal{M}}
\newcommand{\cMc}{\breve{\cM}}
\newcommand{\M}{\mathbf{M}}
\newcommand{\R}{\mathbb{R}}
\renewcommand{\S}{\mathbf{S}}
\newcommand{\T}{^\top}

\newcommand{\ad}[1]{{{\text{ad}}_{#1}}} 
\newcommand{\adT}[1]{{{\text{ad}}_{#1}\T}} 

\newcommand{\X}{\mathbf{X}}
\newcommand{\xxi}{\boldsymbol{\xi}}
\newcommand{\zero}{\mathbf{0}}
\newcommand{\q}{\mathbf{q}}
\newcommand{\qd}{\dot{\q}}

\newcommand{\Pphi}{\boldsymbol{\Phi}}
\newcommand{\llambda}{\boldsymbol{\lambda}}
\newcommand{\J}{\mathbf{J}}
\newcommand{\intL}{\int_0^L}
\newcommand{\w}{\mathbf{w}}
\newcommand{\G}{\mathbf{G}}
\newcommand{\cG}{\mathcal{G}}
\newcommand{\cGc}{\breve{\cG}}

\newcommand{\Y}{\mathbf{Y}}

\newcommand{\Oomega}{\boldsymbol{\Omega}}
\newcommand{\Ppsi}{\boldsymbol{\Psi}}

\newcommand{\W}{\mathbf{W}}
\newcommand{\Wc}{\breve{\W}}

\newcommand{\SrcA}{\S_X}
\newcommand{\SrcB}{\S_Y}
\newcommand{\DrainA}{\Oomega_X}
\newcommand{\DrainB}{\Oomega_Y}

\newcommand{\bfv}[0]{\mathbf{v}}
\newcommand{\bfxi}[0]{\boldsymbol{\xi}}
\newcommand{\bfnu}[0]{\boldsymbol{\nu}}
\newcommand{\bfu}[0]{\mathbf{u}}
\newcommand{\bfo}[0]{\boldsymbol{\omega}}

\usepackage{algorithm}
\usepackage{algpseudocode}

\begin{document}

\title{Continuum Robot Dynamics: Unifying Structures, Coriolis Factorizations, and Efficient Algorithms}

\author{Caleb Rucker$^{1}$, Samuel Tobin$^{1}$, Carter Hatch$^{1}$, Patrick Wensing$^{2}$\thanks{$^1$Department of Mechanical and Aerospace Engineering, University of Tennessee, Knoxville, TN 37966, USA. \texttt{caleb.rucker@utk.edu}}, \thanks{$^2$Department of Aerospace and Mechanical Engineering, University of Notre Dame, IN 46556, USA. \texttt{pwensing@nd.edu}}\thanks{This work has been submitted to the IEEE for possible publication in Transactions on Robotics. Copyright may be transferred without notice, after which this version may no longer be accessible.}}

\maketitle

\begin{abstract}

A prominent dynamic modeling paradigm for soft and continuum robots is based on parameterizing the Cosserat strain variables in terms of basis functions (known as the geometric variable-strain (GVS) approach). With the basis-function coefficients as generalized coordinates, this approach derives the dynamics by projecting the continuous Newton-Euler equations for a Cosserat rod into the generalized coordinate space. In this paper, we show that the same variable-strain dynamic model arises using only the Euler-Lagrange equation, and that the continuous Newton-Euler form is recovered by applying the adjoint method to calculate the Euler-Lagrange terms. In the process, we correct a published formula for the Jacobian time derivative and discuss methods for efficient integration of model terms, including continuum analogs of leading methods in rigid-body dynamics, facilitated again by the adjoint method. We further explore Coriolis factorizations for GVS models. We show that the main published form of the Coriolis matrix does not satisfy the passivity property, and we characterize the set of admissible factorizations which do. We then provide the unique Christoffel-consistent Coriolis matrix which has additional desirable properties in control and simulation. We illustrate the benefit of using the Christoffel-consistent Coriolis matrix in a passivity-based control example. This set of developments unifies and enhances the current understanding of continuum robot dynamics, makes simulating them more accessible and efficient, and paves the way for advanced control schemes. 

\end{abstract}

\IEEEpeerreviewmaketitle

\section{Introduction}

Continuum robots are actuatable structures that are continuously flexible along a spatial dimension. A major engineering research area of the past two decades, they have great potential for manipulation and locomotion in dynamic contexts \cite{Chen_SoftRobotsSurvey,russo_sadati_dong_mohammad_walker_bergeles_xu_axinte_2023}. Computational dynamic models for continuum robots are highly useful for design, simulation, planning, sensing, and control, and have been developed using a variety of approaches \cite{GilbertReview2021, della_santina_review}.  
Classical Cosserat rod models describe the dynamic Newtonian force and moment balance in differential form and connect it to the deformed geometry of the rod through constitutive laws that capture bending, torsion, shear, and extension modes \cite{Antman,GilbertReview2021,TummersCosseratRod}. This forms a set of partial differential equations (PDEs) that can be solved by various discretization and nonlinear solution techniques, such as finite difference schemes and shooting methods \cite{Renda_ModelingStructuredOverview,till_aloi_rucker_2019}.  Consistent with this, as reviewed in \cite{Sadati2023,GilbertReview2021} models can also be obtained by parameterizing an assumed functional form for the deformed geometry (e.g., constant curvature, constant strain, or a generalized strain basis) and then deriving the dynamics under this assumption using a combination of mechanics principles: Lagrangian, virtual work, and D'Alembert projection from the continuous Cosserat Newton-Euler form. This approach generates models in the familiar second-order robot dynamics form, analogous to rigid-link robots and convenient for control. The most general model category in this approach is known as the geometric variable strain (GVS) approach.  

\subsection{Progress in Geometric Variable Strain Models}
The GVS approach was first proposed by Renda et al. in \cite{Renda2020} as a generalization of the piecewise-constant curvature \cite{Webster2010Review,Falkenhahn2015,Godage2016} and piecewise-constant strain \cite{Renda2018} parameterizations, by parameterizing the geometric strain (bending, torsion, shear, and extension) along the robot length using a linear combination of general basis functions. Taking this approach, the GVS statics of tendon-actuated continuum robots without external loads was formulated in \cite{Renda2020} and validated against the full continuous Cosserat model of \cite{Rucker2011}. The approach was then generalized to dynamics with external loads by Boyer et al. in \cite{Boyer2021}, where the dynamic model quantities (mass matrix, Coriolis terms, etc.) were computed numerically from continuous Newton-Euler forward and backward passes using the Cosserat dynamic PDEs, analogous to how dynamic model terms for rigid robots are constructed by multiple recursive Newton-Euler passes. Caasenbrood et al. \cite{Caasenbrood2022} then cast the model in a port-Hamiltonian form for energy-shaping control and formed the dynamic quantities via Jacobian-based projections of the continuous Newton-Euler equilibrium, while Li et al. \cite{Li2023}  provided the special case of piecewise linear strain in a similar manner. Renda et al. \cite{Renda2024} then showed how to define the basis functions implicitly so that exact statics solutions can be achieved with a minimal number of modes, and Boyer et al. explored coupling to rigid links and implicit time integration through the Newton-Euler approach \cite{Boyer2024}. The GVS model was applied in \cite{Mishra2025} to cable-driven robots in construction 3D printing. Mathew et al. then extended the approach to include time-dependent basis functions \cite{Matthew2025}, and showed how to compute derivatives of the model under implicit time-integration schemes using a Newton-Euler approach \cite{Matthew2026} building on rigid-body derivative algorithms \cite{JainRodriguez1993, Singh2022}. GVS models have now been implemented in publicly available Matlab simulators SoRoSim \cite{Matthew2023Sorosim} and  Sorotoki \cite{Caasenbrood2024}.

It is notable that the GVS modeling to date has used the continuous Cosserat Newton-Euler dynamic equilibrium PDEs in some way to derive the dynamic equations. The main two approaches are: (1) perform multiple forward and backward passes of conventional Newton-Euler integrations, projecting the results onto the GVS basis in a Ritz sense via virtual work, or (2) project, in a D'Alembert sense, the Newton-Euler system into generalized coordinates using the GVS Jacobian and virtual work. Recently, \cite{Ouyoucef2025} elegantly surveyed these two approaches and showed they are in fact equivalent and duals of each other with different advantages (see Figure 2 in that work for a helpful visual).  
One exception which does not begin with the Newton-Euler PDE system is \cite{Johnston2025} which uses Euler-Lagrange and approximates the Christoffel symbols and Coriolis terms numerically via finite differences on the mass matrix. A hybrid approach by Caasenbrood et al.~\cite{Caasenbrood2023} begins with Euler-Lagrange and then states a Coriolis matrix by analogy to known rigid-body results which are themselves derived from the recursive Newton-Euler equations.

\subsection{Contributions}

In this paper, we first provide additional perspective on GVS dynamics by obtaining them from a purely Lagrangian approach using only the Euler-Lagrange equation, without appealing to any form of the recursive Newton-Euler or Cosserat equilibrium equations. In the process, we highlight and correct an error in a commonly published formula for the time derivative of the Jacobian used in GVS models. We discuss accessible computation of all dynamic model terms via a single numerical integration along the length.

We then connect the Lagrangian dynamics model back to the continuous Newton-Euler Cosserat equilibrium equations by showing that they arise naturally from the Euler-Lagrange equations by applying the adjoint method of gradient computation. We believe this is a new unifying insight on the mathematical connection between the two dynamic forms. The adjoint approach then also allows us to recover various algorithmic expressions for the mass matrix, including the continuum analog of the Composite-Rigid-Body Algorithm.

We then turn our attention to the Coriolis terms in the GVS model and the implications of different Coriolis factorizations. We show that the most commonly reported Coriolis matrix for GVS models does not satisfy the passivity property (is not admissible) and derive a general form for a set of admissible factorizations, making connections to known rigid-link results. We then provide the unique Christoffel-consistent Coriolis matrix, which has an advantageous torsion-free property. We again use the adjoint method to derive continuum analogs of leading rigid-link Coriolis-matrix algorithms. We also show how the Christoffel-consistent Coriolis matrix facilitates implicit integration because of its connection to linearization.

We finally illustrate the difference between Coriolis factorizations when implementing a passivity-based controller in an example trajectory tracking control problem. The Christoffel-consistent factorization produces the smoothest configuration space trajectories with the least jerk. On the whole, we believe this set of results will be of use to the soft and continuum robotics research community as the GVS approach is increasingly prevalent in simulation and control.

\section{Variable Strain Kinematics}

The robot configuration is described by a material attached reference frame $\mathbf{T}(s):\mathbb{R}\rightarrow\text{SE}(3)$ 
\begin{equation}
   \mathbf{T}(s)=\begin{bmatrix} \mathbf{R}(s) &\mathbf{p}(s) \\
   0\ 0\ 0 & 1
   \end{bmatrix}
\end{equation}
with rotation matrix $\mathbf{R}(s):\mathbb{R}\rightarrow\text{SO}(3)$ and $\mathbf{p}(s):\mathbb{R}\rightarrow\mathbb{R}^3$
where $s$ is the arc length along the robot in the stress-free reference state. The reference frame is differentially related to a body-frame twist vector $\bfxi(s)=[\bfv^\top\ \bfu^\top]^\top\in \mathbb{R}^6$ as
\begin{equation}
\label{eq:Tprime}
\begin{aligned}
\mathbf{T}^\prime=&\mathbf{T}\widehat{\boldsymbol{\xi}}(s)
 \end{aligned}
\end{equation}
where $\prime$ denotes a derivative with respect to $s$, and $\ \widehat{}\ $ and $\wedge$ map $\mathbb{R}^6$ to the Lie algebra $\mathfrak{se}(3)$ as
\begin{equation}
\widehat{\bfxi}=\begin{bmatrix}
\mathbf{v} \\ \mathbf{u}
\end{bmatrix}^\wedge=\begin{bmatrix} 0 & -u_z & u_y & v_x\\
u_z & 0 & -u_x & v_y\\
-u_y & u_x & 0 & v_z\\
0& 0& 0& 0
\end{bmatrix}
\end{equation}
for body-frame linear rate of change $\mathbf{v}=[v_x\ v_y\ v_z]^\top$ and angular rate of change $\mathbf{u}=[u_x\ u_y\ u_z]^\top$. Note that we adopt the convention of listing the linear rate first, following \cite{MLS94, Barfoot}, but angular first is also common, as in \cite{Lynch,selig}. The choice of convention affects the definitions of adjoints, etc. but the dynamic equations are the same regardless of the convention used. We use $\vee$ to denote the inverse of $\wedge$ and $\ \widehat{}\ $, such that $(\widehat{\bfxi})^\vee=(\bfxi^\wedge)^\vee=\bfxi$. Note that following \cite{MLS94}, we also use $\ \widehat{}\ $ to denote the mapping from $\mathbb{R}^3$ to $\mathfrak{so}(3)$ consistent with the cross product such that $\widehat{\mathbf{a}}\mathbf{b}=\mathbf{a}\times\mathbf{b}$.

In variable-strain models, the twist-vector is parameterized as a linear combination of basis functions:
\begin{equation}
\begin{aligned}
 \bfxi(s)=&\sum_{i=1}^n q_i\boldsymbol{\varphi}_i(s)+\bfxi^*(s)= \boldsymbol{\Phi}(s)\mathbf{q}+\bfxi^*(s)
 \end{aligned}
\end{equation}
where $\boldsymbol{\Phi}(s)=[\boldsymbol{\varphi}_1\ \boldsymbol{\varphi}_2\dots\boldsymbol{\varphi}_n]$ is a $6\times n$ matrix of basis functions,  $\mathbf{q}$ is an $n\times 1$ vector of coefficients which serve as generalized coordinates, and $\bfxi^*(s)$ is an arbitrary reference twist vector corresponding to a stress-free reference state. 

The continuous formulas in this paper apply generally to any choice of basis functions, including, e.g., global parameterizations based on orthogonal polynomials or Fourier series terms, as well as the special cases of piecewise constant curvature (PCC), piecewise constant strain (PCS), and piecewise linear strain. We will later find it convenient to lump various piecewise models into a single category called piecewise-GVS (P-GVS), where the columns of $\Pphi$ can be grouped into $N$ piecewise segments corresponding to arc length intervals $\mathcal{S}_1 = [0, s_1]$, $\ldots$, $\mathcal{S}_N = [s_{N-1}, s_N]$, so that $\Pphi(s) = [\Pphi_1(s), \ldots, \Pphi_N(s)]$ and each $\Pphi_i(s) \in \R^{6 \times p}$ satisfies $ \Pphi_i(s)= \zero$ when $s\notin \mathcal{S}_i$, where $p$ is the number of local basis functions. Note that this includes PCC/PCS as special cases, but it does not include the piecewise-linear strain model of \cite{Li2023} because its enforcement of strain continuity across segment boundaries necessitates overlapping basis function regions, precluding the column grouping above.  However, P-GVS does include generally any piecewise model that does not embed continuity of strain at segment boundaries, which could include versions of piecewise linear, polynomial, or Fourier. 

We note that implicitly defined basis functions have also been shown to be useful \cite{Renda2024}, as well as time dependent ones \cite{Matthew2025}, but we limit the current paper to explicit functions of $s$ for clarity. Note also that we should have $\|\mathbf{v}^*\|=1$ so that $s$ corresponds to arc length in the reference state. We will later write stiffness and inertial terms assuming $\mathbf{v}^*=[0\ 0\ 1]^\top$ ($z$-axis points along the robot tangent in the undeformed state), but the developments herein do not depend on this convention.

\subsection{Integrating the Reference Frame}

If the generalized coordinates are known, the frame $\mathbf{T}(s)$ can be constructed by numerical integration of (\ref{eq:Tprime}) from $0$ to $s$. 
 We note that explicit Runge-Kutta algorithms generally do not strictly preserve underlying invariants of an ODE (e.g., orthonormality of a rotation matrix). Thus, in some contexts, such as orbital mechanics or rigid-body dynamics over long time intervals, they are not suitable for reference frames. 
 
 Because of this, many GVS works use a Magnus expansion to perform geometric integration of $\mathbf{T}(s)$, ensuring preservation of the properties of $\text{SE}(3)$. However, in practice this is not always necessary. Standard explicit Runge-Kutta integrators can preserve the properties of $\text{SE}(3)$ well enough in most configurations. For example, if $\bfxi=[0\ 0\ 1\ \frac{2\pi}{\sqrt{3}}\ \frac{2\pi}{\sqrt{3}}\ \frac{2\pi}{\sqrt{3}}]^\top$ is used to integrate $\mathbf{T}(s)$ over $s\in[0\ 1]$ (a large angular change of $2\pi$), the classic RK4 algorithm with 40 steps produces a position error of $4.1\times 10^{-6}$, a rotation matrix error of $4.5\times 10^{-5}$ (Frobenius norm), and an orthogonality error of $1.2\times 10^{-5}$ (Frobenius norm of $\mathbf{R}^{-1}-\mathbf{R}^\top$). The orthogonality error is always a fraction of the total approximation error in the rotation, and this fraction shrinks as the step size is reduced, according to the order of the integration method. 

In any case, the methods we propose herein do not assume a particular choice of integrator for the frame $\mathbf{T}(s)$, and we will show that most dynamic terms can be calculated independently of $\mathbf{T}(s)$, which is somewhat of a departure from prior work. 

\subsection{Velocities and Jacobians}
\label{sec:numericalJacobians}

The spatial- and body- velocities $\mathbf{V}_s=[\bfnu_s^\top\ \bfo_s^\top]^\top$ and $\mathbf{V}_b=[\bfnu_b^\top\ \bfo_b^\top]^\top$ and the corresponding Jacobians relating them to the coordinate derivatives are defined such that 
\begin{equation}
\begin{aligned}
(\dot{\mathbf{T}}\mathbf{T}^{-1})^\vee=\mathbf{V}_s=\mathbf{J}_{s}\dot{\mathbf{q}} \ \ \ \ \ \ 
(\mathbf{T}^{-1}\dot{\mathbf{T}})^\vee=\mathbf{V}_b=\mathbf{J}_{b}\dot{\mathbf{q}}
\end{aligned}
\end{equation}
where $\dot{}$ denotes a derivative with respect to time $t$. The body and spatial velocities are related by the adjoint form of $\mathbf{T}$: 
\begin{equation}
\label{eq:similarity2}
\mathbf{V}_s=\text{Ad}_\mathbf{T}\mathbf{V}_b  \ \ \ \ \text{where} \ \ \ \ \text{Ad}_\mathbf{T}\equiv
\begin{bmatrix}
\mathbf{R} && \widehat{\mathbf{p}}\mathbf{R}  \\ \mathbf{0}
&& \mathbf{R}
\end{bmatrix}
\end{equation}
and the derivative of the transformation adjoint is given by 
\begin{equation}
\label{eq:Adjoint_derivative}
\frac{d}{dt}\left(\text{Ad}_{\mathbf{T}}\right)= \text{Ad}_{\mathbf{T}}\text{ad}_{\mathbf{V}_b} = \text{ad}_{\mathbf{V}_s}\text{Ad}_{\mathbf{T}}
\end{equation}
where for $\mathbf{V}=[\bfnu^\top\ \bfo^\top]^\top$, the adjoint form of $\mathbf{V}$ is
\begin{equation}
\label{eq:adjoint_form}
\text{ad}_{\mathbf{V}} = \begin{bmatrix}
\widehat{\bfo} & \widehat{\bfnu} \\ \mathbf{0}
& \widehat{\bfo}\end{bmatrix}
\end{equation}
such that $\text{ad}_{\mathbf{V}_a}\mathbf{V}_b=\left(\widehat{\mathbf{V}}_a\widehat{\mathbf{V}}_b-\widehat{\mathbf{V}}_b\widehat{\mathbf{V}}_a\right)^\vee=-\text{ad}_{\mathbf{V}_b}\mathbf{V}_a$.

We can find a compatibility relationship between velocity and the time derivative of strain by equating the mixed partial derivatives of $\mathbf{T}$:
\begin{equation}
\begin{aligned}
\dot{\mathbf{T}}^\prime=
    \frac{\partial}{\partial s}\left(\mathbf{T}\widehat{\mathbf{V}}_b\right)&=\frac{\partial}{\partial t}\left(\mathbf{T}\widehat{\boldsymbol{\xi}}\right) \\ \mathbf{T}\widehat{\boldsymbol{\xi}}\widehat{\mathbf{V}}_b+\mathbf{T}\widehat{\mathbf{V}}^\prime_b&=\mathbf{T}\widehat{\mathbf{V}}_b\widehat{\boldsymbol{\xi}}+\mathbf{T}\widehat{\dot{\boldsymbol{\xi}}}
\end{aligned}
\end{equation}  
Reduction using the adjoint then yields
\begin{equation}
\label{eq:Vbprime}
\begin{aligned}
\mathbf{V}^\prime_b&=\dot{\boldsymbol{\xi}}-\text{ad}_{\bfxi}\mathbf{V}_b
\end{aligned}
\end{equation}
The same analysis performed using the spatial velocity yields
\begin{equation}
\label{eq:compatibilityT1}
\begin{aligned}
\mathbf{V}^\prime_s&=\text{Ad}_{\mathbf{T}}\dot{\boldsymbol{\xi}}
\end{aligned}
\end{equation}
Now if we define the Jacobians as functions of $s$ where they describe the relationship between $\dot{\mathbf{q}}$ and the velocities at $s$, we can derive differential equations for them  by observing that the compatibility equations (\ref{eq:Vbprime}) and (\ref{eq:compatibilityT1}) can be written
\begin{equation}
\label{eq:velocityODES}
\begin{aligned}
\mathbf{V}^\prime_b&=\dot{\boldsymbol{\xi}}-\text{ad}_{\boldsymbol{\xi}}\mathbf{V}_b=(\boldsymbol{\Phi}-\text{ad}_{\bfxi}\mathbf{J}_{b})\dot{\mathbf{q}}
\\ \mathbf{V}^\prime_s&=\text{Ad}_{\mathbf{T}}\dot{\boldsymbol{\xi}} = \text{Ad}_{\mathbf{T}}\boldsymbol{\Phi}\dot{\mathbf{q}}
\end{aligned}
\end{equation}
Then we compare to the derivatives of the Jacobian definitions: 
\begin{equation}
\begin{aligned}
\mathbf{V}_s^\prime=\mathbf{J}_{s}^\prime\dot{\mathbf{q}}
\ \ \ \ \ \ 
\mathbf{V}_b^\prime=\mathbf{J}_{b}^\prime\dot{\mathbf{q}}
\end{aligned}
\end{equation}
Noting that the equivalences must hold for all possible $\dot{\mathbf{q}}$, and the Jacobians themselves are not functions of $\dot{\mathbf{q}}$ we can write by identification
\begin{equation}
\label{eq:Jacobian_s_derivatives}
\begin{aligned}
\mathbf{J}_{b}^\prime=\boldsymbol{\Phi}-\text{ad}_{\bfxi}\mathbf{J}_{b} 
\ \ \ \ \ \ \ \ 
\mathbf{J}_{s}^\prime=\text{Ad}_{\mathbf{T}}\boldsymbol{\Phi}
\end{aligned}
\end{equation}
We can then evaluate either of these Jacobians by numerically integrating their ODEs as an initial value problem (IVP) with a zero-matrix initial condition. Alternatively, in the case of the spatial Jacobian, the right hand side has no dependence on $\mathbf{J}_{s}$, so a general quadrature procedure could be used once $\mathbf{T}$ is known, i.e.,
\begin{equation}
\label{eq:Js}
\begin{aligned}
\mathbf{J}_{s}(s)=&\int_0^s\text{Ad}_{\mathbf{T}(\sigma)}\boldsymbol{\Phi}(\sigma) d\sigma
\end{aligned}
\end{equation}
An equivalent quadrature-amenable solution for $\mathbf{J}_{b}$ can be obtained by recognizing that $\text{Ad}_{\mathbf{T}(s)}\mathbf{J}_{b}(s)=\mathbf{J}_{s}(s)$:
\begin{equation}
\label{eq:Jbint}
\begin{aligned}
\mathbf{J}_{b}(s)=&\text{Ad}_{\mathbf{T}^{-1}(s)}\int_0^s\text{Ad}_{\mathbf{T}(\sigma)}\boldsymbol{\Phi}(\sigma) d\sigma
\end{aligned}
\end{equation}
It can also be verified by direct differentiation that this satisfies the ODE defining $\mathbf{J}_{b}$, and its zero initial condition.

The implementer has the choice of whether to integrate an IVP or use quadrature to evaluate an integral. Quadrature may have higher accuracy, but we propose, as explored in \cite{Caasenbrood2023}, that it is more convenient and accessible to code all the dynamic model terms in this paper using a combined IVP solve, because the integral forms often depend on other quantities that must also be integrated. Evaluating these by quadrature requires successive evaluation of each one in a particular order, followed by interpolant construction and sampling during future quadratures. This gets complicated quickly, especially when using the Magnus expansion to compute $\mathbf{T}(s)$. In contrast, the IVP method is simple to code and does not require any interpolants to be built, stored, or sampled. We provide further details in later sections of this paper.

\subsection{Jacobian Time Derivatives}

 We can simply take the time derivative of (\ref{eq:Jacobian_s_derivatives}) to get ODEs describing the time derivatives of the Jacobians as
\begin{align}
\label{eq:Jbdotprime}
\dot{\mathbf{J}}_{b}^\prime=&-\text{ad}_{\dot{\bfxi}}\mathbf{J}_{b}-\text{ad}_{\bfxi}\dot{\mathbf{J}}_{b}
\\
\label{eq:Jsdotprime}
\dot{\mathbf{J}}_{s}^\prime=&
\text{Ad}_{\mathbf{T}}\text{ad}_{\mathbf{V}_b}\boldsymbol{\Phi}
\end{align}
We can numerically integrate either  of these as an initial value problem with zero initial condition, or in the spatial case compute the integral 
\begin{equation}
\label{eq:Jsdot}
\begin{aligned}
\dot{\mathbf{J}}_{s}(s)=
\int_0^s\text{Ad}_{\mathbf{T}(\sigma)}\text{ad}_{\mathbf{V}_b(\sigma)}\boldsymbol{\Phi}(\sigma)d\sigma
\end{aligned}
\end{equation}
by quadrature based on a previously computed $\mathbf{V}_{b}(s)$ and $\mathbf{T}(s)$. This integral form can also be obtained by directly differentiating (\ref{eq:Js}). For the body Jacobian, we can differentiate the relationship $\mathbf{J}_{s}=\text{Ad}_{\mathbf{T}}\mathbf{J}_{b}$ to obtain
\begin{equation}
\begin{aligned}
\dot{\mathbf{J}}_{s} =\text{Ad}_{\mathbf{T}}\text{ad}_{\mathbf{V}_b}\mathbf{J}_{b}+
\text{Ad}_{\mathbf{T}}\dot{\mathbf{J}}_{b}
\end{aligned}
\end{equation}
and thus the body-Jacobian derivative is:
\begin{equation}
\label{eq:Jbdotint}
\begin{aligned}
\dot{\mathbf{J}}_{b}=-\text{ad}_{\mathbf{V}_b(s)}\mathbf{J}_{b}(s)+
\text{Ad}^{-1}_{\mathbf{T}(s)}\int_0^s\text{Ad}_{\mathbf{T}(\sigma)}\text{ad}_{\mathbf{V}_b(\sigma)}\boldsymbol{\Phi}(\sigma)d\sigma
\end{aligned}
\end{equation}
The same result is also obtained by directly differentiating (\ref{eq:Jbint}), and it can also be verified that this satisfies  (\ref{eq:Jbdotprime}) by direct substitution. 

\begin{remark}
    \label{rem:Jdot}
At this point we must note that the body Jacobian derivatives used in \cite{Ouyoucef2025,Matthew2025,Matthew2026,Renda2024,Caasenbrood2023} appear to be incorrect, as they are missing the first term $-\text{ad}_{\mathbf{V}_b(s)}\mathbf{J}_{b}(s)$ shown in our result above. 
Caasenbrood et al. \cite{Caasenbrood2022} contains the correct $\dot{\mathbf{J}}_b$ while the implementation in their concurrent work \cite{Caasenbrood2023} implies the same missing term. New versions of these two works appear as recent book chapters,  \cite{Caasenbrood2027b} and \cite{Caasenbrood2027a} respectively.

To elaborate on the source of the discrepancy, in these works (of which the clearest example is \cite{Ouyoucef2025}), the Jacobian time derivative is typically obtained by inspection of the body-frame acceleration equation (the time derivative of (\ref{eq:velocityODES})):
\begin{equation}
\dot{\mathbf{V}}^\prime_b=\ddot{\bfxi}+\text{ad}_{\mathbf{V}_b}\dot{\bfxi}-\text{ad}_{\bfxi}\dot{\mathbf{V}}_b
\end{equation}
and its solution
\begin{equation}
\label{eq:vbdot}
\begin{aligned}
\dot{\mathbf{V}}_{b}=&
\left(\text{Ad}^{-1}_{\mathbf{T}(s)}\int_0^s\text{Ad}_{\mathbf{T}(\sigma)}\text{ad}_{\mathbf{V}_b(\sigma)}\boldsymbol{\Phi}(\sigma)d\sigma\right)\dot{\mathbf{q}}\\
&+\left(\text{Ad}^{-1}_{\mathbf{T}(s)}\int_0^s\text{Ad}_{\mathbf{T}(\sigma)}\boldsymbol{\Phi}(\sigma) d\sigma\right)\ddot{\mathbf{q}}
\end{aligned}
\end{equation}
The matrix in front of $\dot{\mathbf{q}}$ is then often identified as the body-Jacobian derivative by comparison to $\dot{\mathbf{V}}_b=\dot{\mathbf{J}}_b\dot{\mathbf{q}}+\mathbf{J}_b\ddot{\mathbf{q}}$. However, the logic of this comparison does not hold because, unlike $\mathbf{J}_b$, $\dot{\mathbf{J}}_b$ is itself a function of $\dot{\mathbf{q}}$. In general terms, $\mathbf{A}(\mathbf{x})\mathbf{x}=\mathbf{B}(\mathbf{x})\mathbf{x}\ \forall \mathbf{x} \not\Rightarrow\mathbf{A}(\mathbf{x})=\mathbf{B}(\mathbf{x})$. Practical implications of this subtle error may not have been noticed yet because the Jacobian derivative is  mostly used to compute the product $\dot{\mathbf{J}}_b\dot{\mathbf{q}}$. This product is correct even with the incorrect Jacobian derivative, because the missing term gets annihilated when multiplied by $\dot{\mathbf{q}}$. However, the correct Jacobian derivative is needed to obtain the passivity-preserving Coriolis factorizations we explore later, which have implications for control \cite{Kim2026}.
\end{remark}

\section{Lagrangian Dynamics}

We now derive the standard second-order dynamic system for a general tendon-actuated continuum robot in variable-strain generalized coordinates using a purely Lagrangian approach. The result will be exactly what prior work has obtained by starting with the Cosserat Newton-Euler dynamic balance and performing the Jacobian-based projection \cite{Ouyoucef2025}. The purely Lagrangian approach provides additional clarity and a streamlined alternative derivation not dependent on the Cosserat equations. 

\subsection{Energy, Power, and Generalized Forces}

 Using the basis function representation, we can write the elastic potential energy stored in a robot configuration by integrating the energy density along the length as
\begin{equation}
\label{eq:elasticenergy}
\begin{aligned}
    \mathcal{U}=&\frac{1}{2}\int_0^L(\bfxi-\bfxi^*)^\top\mathcal{K}(\bfxi-\bfxi^*)ds =
    \frac{1}{2}\mathbf{q}^\top{\mathbf{K}}\mathbf{q}\\  & \text{where}\ \ \ \ {\mathbf{K}}=\int_0^L\boldsymbol{\Phi}^\top\mathcal{K}\boldsymbol{\Phi}ds
    \end{aligned}
\end{equation}
and $\mathcal{K}$ is the body-frame stiffness matrix, which for a uniform linearly elastic material is
    \begin{equation}
    \begin{aligned}
    \mathcal{K}=&\begin{bmatrix}  \  \ \ \ 
    A\left[\begin{smallmatrix}
        G & 0 & 0\\
        0 & G & 0 \\
        0 & 0 & E 
    \end{smallmatrix}\right] & 
    \left[\begin{smallmatrix}
        G & 0 & 0\\
        0 & G & 0 \\
        0 & 0 & E 
\end{smallmatrix}\right]A\widehat{\mathbf{r}}_c^\top\ \\ \\
    \ A\widehat{\mathbf{r}}_c
    \left[\begin{smallmatrix}
        G & 0 & 0\\
        0 & G & 0 \\
        0 & 0 & E 
    \end{smallmatrix}\right] &
    \left[\begin{smallmatrix}
        EI_{xx} & -EI_{xy} & 0\\
        -EI_{xy} & EI_{yy} & 0 \\
        0 & 0 & GI_{zz}
    \end{smallmatrix}\right] 
    \end{bmatrix}
    \end{aligned}
\end{equation} 
where $A$ is the cross section area, $\mathbf{r}_c=[x_c\ y_c\ 0]\T$ is the centroid in the body frame, $I_{xx}$, $I_{yy}$, $I_{xy}$, and $I_{zz}$ are the second area moments of the cross section, $E$ is Young's modulus, and $G$ is the shear modulus. Note that for non-circular cross sections $I_{zz}$ is conventionally replaced with a modified (weaker) torsion constant to account for the uneven distribution of torsional shear in a cross section. Note also that if a Kirchhoff rod model is used, the basis functions will have zeros in all the $\mathbf{v}$ spots, which eliminates all but the lower-right block.

Similarly, we can write the kinetic energy by integrating its density along the length: 
\begin{equation}
\label{eq:kinetic}
\begin{aligned}
\mathcal{T}=&\frac{1}{2}\int_0^L\mathbf{V}^\top\mathcal{M}\mathbf{V} ds= \frac{1}{2}\dot{\mathbf{q}}^\top\mathbf{M}(\mathbf{q})\dot{\mathbf{q}}  \\ &\text{where} \ \ \ \ \ \mathbf{M}(\mathbf{q})=\int_0^L\mathbf{J}^\top\mathcal{M}\mathbf{J} ds 
\end{aligned}
\end{equation} 
and $\mathcal{M}$ is the inertial density tensor 
\begin{equation}
\mathcal{M}=\rho \begin{bmatrix}  A \mathbf{I} &  A \widehat{\mathbf{r}_c}^\top \\  A\widehat{\mathbf{r}}_c & \left[\begin{smallmatrix}
    I_{xx} & I_{xy} & 0 \\
    I_{xy} & I_{yy} & 0\\
    0 & 0 & I_{zz}
    \end{smallmatrix}\right]
\end{bmatrix}
\end{equation}
where $\rho$ is the material density and $\mathbf{I}$ is the identity matrix.  Note that in this section we have dropped the $b$ subscript  for visual clarity, thus $\mathbf{V}=\mathbf{V}_b$ and $\mathbf{J}=\mathbf{J}_b$ from here forward.  

 Assuming that internal material damping exists in parallel to elasticity (Kelvin-Voigt damping), acting on the time derivative of the strain variables, we can write a Rayleigh dissipation function (defined as 1/2 the power dissipated):
 \begin{equation}
 \begin{aligned}
    \mathcal{R}=&\frac{1}{2}\int_0^L\dot{\bfxi}^\top\mathcal{B}\dot{\bfxi} ds=
    \frac{1}{2}\dot{\mathbf{q}}^\top{\mathbf{B}}\dot{\mathbf{q}}\\  & \text{where}\ \ \ \ {\mathbf{B}}=\int_0^L\boldsymbol{\Phi}^\top\mathcal{B}\boldsymbol{\Phi}ds
    \end{aligned}
\end{equation}
where $\mathcal{B}=\alpha\mathcal{K}$ and $\alpha$ is a parameter which can be tuned to achieve a desired decay rate for vibrations.

The power input by an external body wrench distribution $\mathbf{w}_b$ and an applied point wrench $\mathbf{W}_b$ at $\mathbf{T}(s=L)=\mathbf{T}_L$ 
is
\begin{equation}
\begin{aligned}
    \mathcal{P}_e =&\int_0^L\mathbf{w}_b^\top\mathbf{V} ds + \mathbf{W}_b^\top\mathbf{V}(L)
    \\
    =& \int_0^L\mathbf{w}_b^\top\mathbf{J}\dot{\mathbf{q}}\ ds +\mathbf{W}_b^\top\mathbf{J}(L)\dot{\mathbf{q}}=\mathcal{Q}_e^\top\dot{\mathbf{q}}
\end{aligned}
\end{equation}
the form of which reveals that the generalized external force is 
\begin{equation}
\label{eq:cosserat_statics_energy}
\mathcal{Q}_e=\int_0^L\mathbf{J}^\top\mathbf{w}_b ds +\mathbf{J}^\top(L)\mathbf{W}_b
\end{equation} 

Continuum robots may be constructed with a variety of actuation methods which create structural forces. As a representative example, we here consider the common case of tendon actuation with tendon tensions $\boldsymbol{\tau}=[\tau_1 \ \dots \ \tau_k]^\top$ and tendon path lengths $\boldsymbol{\ell}=[\ell_1 \ \dots \ \ell_k]^\top$. The power input by the actuation is the sum of the tendon tension vectors dotted with the respective velocities of the tendon bases (the tendon path length derivatives):
\begin{equation}
\begin{aligned}
    \mathcal{P}_a=\sum_{i=1}^k -\tau_i \dot{\ell}_i = -\boldsymbol{\tau}^\top \dot{\boldsymbol{\ell}}
    \end{aligned}
\end{equation}
The negative sign is needed because an increase in path length moves the tendon base forward, in opposition to the tension vector.\footnote{In some other works, the opposite sign convention is taken for tension, which would remove this negative.}  If the $i^{th}$ tendon is routed in a path with body-frame coordinates $\mathbf{r}_i(s)=[x_i(s) \ y_i(s)\ 0]^\top$, the tendon path length and its time derivative are given by
\begin{equation}
\begin{aligned}
    {\ell}_i =& \int_0^{L_i} \|\mathbf{r}_i^\prime+[\mathbf{I} \ \ \widehat{\mathbf{r}}_i^\top]\bfxi\|ds \\
    \dot{\ell}_i =& \int_0^{L_i}\dot{\bfxi}^\top \begin{bmatrix}\mathbf{I} \\ \widehat{\mathbf{r}}_i\end{bmatrix}
    \frac{\left(\mathbf{r}_i^\prime+[\mathbf{I} \ \ \widehat{\mathbf{r}}_i^\top]\bfxi\right)}
    { \|\mathbf{r}_i^\prime+[\mathbf{I} \ \ \widehat{\mathbf{r}}_i^\top]\bfxi\|} ds
\end{aligned}
\end{equation}
where the $i^{th}$ tendon terminates at $s=L_i$. Thus, the power can be written 
\begin{equation}
\begin{aligned}
    \mathcal{P}_a=-\dot{\mathbf{q}}^\top\sum_{i=1}^k \tau_i\int_0^{L_i}\boldsymbol{\Phi}^\top \begin{bmatrix}\mathbf{I} \\ \widehat{\mathbf{r}}_i\end{bmatrix}\mathbf{t}_i ds
    \end{aligned}
\end{equation}
where
\begin{equation}
\begin{aligned}
    \mathbf{t}_i=&
    \frac{\left(\mathbf{r}_i^\prime+[\mathbf{I} \ \ \widehat{\mathbf{r}}_i^\top]\bfxi\right)}
    { \|\mathbf{r}_i^\prime+[\mathbf{I} \ \ \widehat{\mathbf{r}}_i^\top]\bfxi\|} 
\end{aligned}
\end{equation}
is the unit tangent vector of the tendon path in the deformed state. The form of the re-written power then implies the generalized forces associated with tendon actuation are
\begin{equation}
\label{eq:Qa}
\begin{aligned}
\mathcal{Q}_a=\sum_{i=1}^k
-\tau_i\int_0^{L_i}\boldsymbol{\Phi}^\top \begin{bmatrix}\mathbf{I} \\ \widehat{\mathbf{r}}_i\end{bmatrix}\mathbf{t}_i ds=\mathbf{S}(\mathbf{q})\boldsymbol{\tau}
\end{aligned}
\end{equation}
where
$\mathbf{S}(\mathbf{q})\in\mathbb{R}^{n\times k}$ is the actuation matrix defined as
\begin{equation}
\begin{aligned}
\mathbf{S}(\mathbf{q})&=-\left(\frac{\partial \dot{\boldsymbol{\ell}}}{\partial \dot{\mathbf{q}}}\right)^\top
\end{aligned}
\end{equation}
It can be computed numerically with the other model terms by integrating the ODE
\begin{equation}
\begin{aligned}
\mathbf{S}^\prime=-
\boldsymbol{\Phi}^\top\begin{bmatrix} \begin{bmatrix}\mathbf{I} \\ \widehat{\mathbf{r}}_1\end{bmatrix}\mathbf{t}_1\  &  \begin{bmatrix}\mathbf{I} \\ \widehat{\mathbf{r}}_2\end{bmatrix}\mathbf{t}_2 & \dots & \begin{bmatrix}\mathbf{I} \\ \widehat{\mathbf{r}}_k\end{bmatrix}\mathbf{t}_k 
\end{bmatrix}
    \end{aligned}
\end{equation}
with zero initial condition, and setting the $i^{th}$ column of $\mathbf{S}^\prime$ to zero when $s>L_i$.

\subsection{Euler-Lagrange Equations}

The system Lagrangian is
\begin{equation}
\mathcal{L}=\mathcal{T}-\mathcal{U}
\end{equation}
and the Euler-Lagrange equations that define the dynamics are
\begin{equation}
    \left(\frac{d}{dt}\left(\frac{\partial\mathcal{L}}{\partial\dot{\mathbf{q}}}\right)-\frac{\partial\mathcal{L}}{\partial\mathbf{q}}+\frac{\partial \mathcal{R}}{\partial \dot{\mathbf{q}}}\right)^\top=\mathcal{Q}(\mathbf{q})
\end{equation}
where $\mathcal{Q}(\mathbf{q})=\mathcal{Q}_{e}(\mathbf{q})+\mathcal{Q}_{a}(\mathbf{q})$.
Note that the derivative of a scalar with respect to a column vector is interpreted as a row vector consistent with the convention that the derivative of a $n\times 1$ vector with respect to a $m\times 1$ vector is a $n\times m$ matrix. Applying Euler-Lagrange with our system energies above, we get the familiar standard second-order form:
\begin{equation}
\begin{aligned}
    {\mathbf{M}}(\mathbf{q})\ddot{\mathbf{q}}+
    {\mathbf{c}}(\mathbf{q},\dot{\mathbf{q}})+{\mathbf{B}}\dot{\mathbf{q}}+{\mathbf{K}}\mathbf{q}=\mathcal{Q}
    \end{aligned}
\end{equation}
where ${\mathbf{c}}(\mathbf{q},\dot{\mathbf{q}})$ contains the centrifugal and Coriolis terms (henceforth referred to simply as the Coriolis term). 
According to the Euler-Lagrange equation, it is  
\begin{equation}
\begin{aligned}
{\mathbf{c}}(\mathbf{q},\dot{\mathbf{q}})=\dot{{\mathbf{M}}}(\mathbf{q}, \qd )\dot{\mathbf{q}}-\left(\frac{\partial \mathcal{T}}{\partial \mathbf{q}}\right)^\top
    \end{aligned}
\end{equation}
In the next section, we manipulate this into an easily computable form and show its equivalence to the Newtonian-derived GVS models. 

\subsection{Simplifying the Coriolis Terms}

Differentiation of the mass-matrix definition gives
\begin{equation}
\label{eq:Mdot}
\dot{{\mathbf{M}}}(\mathbf{q},\dot{\mathbf{q}})=\int_0^L\dot{\mathbf{J}}^\top\mathcal{M}{\mathbf{J}}+\mathbf{J}^\top\mathcal{M}\dot{\mathbf{J}} ds 
\end{equation}
where the time derivative of the body Jacobian is the solution to the ODE in (\ref{eq:Jbdotprime}) expressed in integral form as (\ref{eq:Jbdotint}).
For the second term in $\mathbf{c}(\mathbf{q},\dot{\mathbf{q}})$, we can write the partial derivative of kinetic energy with respect to $\mathbf{q}$ as 
\begin{equation}
    \frac{\partial\mathcal{T}}{\partial \mathbf{q}}=\int_0^L \mathbf{V}^\top\mathcal{M}\frac{\partial\mathbf{V}}{\partial \mathbf{q}} ds 
\end{equation}
Differentiating the compatibility equation (\ref{eq:Vbprime}) with respect to $\mathbf{q}$ gives the ODE: 
\begin{equation}
\label{eq:partialVprime}
\begin{aligned} \left(\frac{\partial \mathbf{V}}{\partial \mathbf{q}}\right)^\prime=&
\end{aligned}
\end{equation}
with zero initial conditions. The solution to this ODE is then
\begin{equation}
\label{eq:partialV}
\begin{aligned}
\frac{\partial \mathbf{V}}{\partial \mathbf{q}}=\text{Ad}^{-1}_{\mathbf{T}(s)}\int_0^s\text{Ad}_{\mathbf{T}(\sigma)}\text{ad}_{\mathbf{V}(\sigma)}\boldsymbol{\Phi}(\sigma)d\sigma
\end{aligned}
\end{equation}
which can be verified by direct substitution. Comparison to the body Jacobian derivative in  (\ref{eq:Jbdotint}) then reveals \begin{equation}
\label{eq:remarkable}
\begin{aligned}
\frac{\partial \mathbf{V}}{\partial \mathbf{q}}=\dot{\mathbf{J}}+\text{ad}_{\mathbf{V}}\mathbf{J}
\end{aligned}
\end{equation}
We can thus write the kinetic energy gradient as
\begin{equation} 
    \label{eq:partial Tq}\left(\frac{\partial\mathcal{T}}{\partial \mathbf{q}}\right)^\top=\int_0^L (\dot{\mathbf{J}}^\top+\mathbf{J}^\top\text{ad}^\top_{\mathbf{V}})\mathcal{M}\mathbf{V} ds
\end{equation}
Then subbing our results into the Coriolis terms, we get, after cancellation
\begin{equation}
\label{eq:cterms}
\begin{aligned}
\mathbf{c}(\mathbf{q},\dot{\mathbf{q}})
=&\int_0^L\mathbf{J}^\top(\mathcal{M}\dot{\mathbf{J}} -\text{ad}^\top_{\mathbf{V}}\mathcal{M}\mathbf{J}) ds\ \dot{\mathbf{q}}\\
=&\int_0^L\mathbf{J}^\top(\mathcal{M}\dot{\mathbf{J}}\dot{\mathbf{q}} -\text{ad}^\top_{\mathbf{V}}\mathcal{M}\mathbf{V}) ds
    \end{aligned}
\end{equation}
Readers familiar with the GVS model equations will recognize the first line above as exactly the Coriolis terms computed by the Jacobian projection approach derived from the Cosserat PDE's, e.g., as in \cite{Ouyoucef2025}. We have thus arrived at the same model equations using only the Euler-Lagrange equation without ever invoking the Cosserat-Newtonian equilibrium equations.

\begin{algorithm}
\caption{Forward Dynamics}\label{alg:FD}
\begin{algorithmic} 
\Procedure{Forward\_Dynamics}{$\mathbf{q},\dot{\mathbf{q}},\boldsymbol{\tau}$} 
    \State \textbf{Integrate} over $s\in[0 \ L]$:
\begin{equation*}
\begin{aligned}
\mathbf{T}^\prime=&\ \mathbf{T}\widehat{\boldsymbol{\xi}}\\
\mathbf{J}^\prime=&\ \boldsymbol{\Phi}-\text{ad}_{\bfxi}\mathbf{J} \\
\mathbf{M}^\prime=&\ \mathbf{J}^\top\mathcal{M}\mathbf{J}\\
\mathbf{a}^\prime=&\ 
\text{ad}_{\mathbf{V}}\dot{\bfxi}-\text{ad}_{\boldsymbol{\xi}}\mathbf{a}
\\
\mathbf{c}^\prime=&\ \mathbf{J}^\top\left(\mathcal{M}\mathbf{a} -\text{ad}^\top_{\mathbf{V}}\mathcal{M}\mathbf{V}\right)
\\
\mathcal{Q}_e^\prime=&\ \mathbf{J}^\top\mathbf{w}_b\\
\mathcal{Q}_a^\prime=&\ \sum_{i=1}^k -\tau_i\boldsymbol{\Phi}^\top \begin{bmatrix}\mathbf{I} \\ \widehat{\mathbf{r}}_i\end{bmatrix}
    \frac{\left(\mathbf{r}_i^\prime+[\mathbf{I} \ \ \widehat{\mathbf{r}}_i^\top]\bfxi\right)}
    { \|\mathbf{r}_i^\prime+[\mathbf{I} \ \ \widehat{\mathbf{r}}_i^\top]\bfxi\|}\\
\text{where}&\ \ \bfxi=\ \boldsymbol{\Phi}\mathbf{q} +\bfxi^* , \ \   \dot{\bfxi}=\boldsymbol{\Phi}\dot{\mathbf{q}},\ \ \mathbf{V}=\mathbf{J}\dot{\mathbf{q}}\\  \text{and} \  \ &\tau_i\leftarrow 0\ \text{for}\ s>L_i
\end{aligned}
\end{equation*}
\State \textbf{End Integration}
\State \textbf{Linear Solve:}\\
\ \ \ \ \ \ \ \ \ $\ddot{\mathbf{q}}=\mathbf{M}^{-1}\left(\mathcal{Q}_e+\mathcal{Q}_a-\mathbf{K}\mathbf{q}-\mathbf{B}\dot{\mathbf{q}}-\mathbf{c}\right)$
\EndProcedure
\end{algorithmic}
\end{algorithm}

\subsection{Accessible Computation}

We note that it is not necessary to compute the full $6\times n$ $\dot{\mathbf{J}}$ in order to compute the $6\times 1$ product $\dot{\mathbf{J}}\dot{\mathbf{q}}$. Using the previous results for the Jacobian derivative, the product can be computed as the integral
\begin{equation}
\label{eq:Jdqd}
\begin{aligned}
\dot{\mathbf{J}}\dot{\mathbf{q}}=
\text{Ad}^{-1}_{\mathbf{T}(s)}\int_0^s\text{Ad}_{\mathbf{T}(\sigma)}\text{ad}_{\mathbf{V}(\sigma)}\dot{\bfxi} d\sigma
\end{aligned}
\end{equation}
or as the numerical solution to the initial value problem
\begin{equation}
\label{eq:aODE}
\begin{aligned} \mathbf{a}^\prime=&
\text{ad}_{\mathbf{V}}\dot{\bfxi}-\text{ad}_{\boldsymbol{\xi}}\mathbf{a}
\end{aligned}
\end{equation}
with zero initial condition, where we have defined $\mathbf{a}=\dot{\mathbf{J}}\dot{\mathbf{q}}$ for notational clarity.

Thus, a single initial value problem can be set up to simultaneously compute   $\mathbf{T}$, $\mathbf{J}$, ${\mathbf{M}}$, $\mathbf{a}$, $\mathbf{c}(\mathbf{q},\dot{\mathbf{q}})$, $\mathcal{Q}_e(\mathbf{q})$, and $\mathcal{Q}_a(\mathbf{q})$ from the given $\mathbf{q}$, $\dot{\mathbf{q}}$, tendon tensions, and external wrench loads. The matrices ${\mathbf{K}}$ and ${\mathbf{B}}$ are usually constant in time and can thus be precomputed once and stored. 

We summarize the procedure for computing the forward dynamics problem in Algorithm \ref{alg:FD}. Given $\mathbf{q}$, $\dot{\mathbf{q}}$, and $\mathbf{\tau}$, we integrate the terms necessary to build the dynamic model, from $s=0$ to $s=L$, where all initial conditions are zero except $\mathbf{T}(0)=\mathbf{T}_0$.\footnote{We have here formulated the dynamics assuming a fixed base, but extensions to a moving-base case can be made by modifying the initial conditions appropriately.} We then solve the resulting linear system for the generalized coordinate accelerations if desired. Note that none of the dynamic terms actually depend on $\mathbf{T}$, with the possible exception of $\mathcal{Q}_e$, since we may need $\mathbf{T}$ to map a globally defined external load to the equivalent body-frame wrench $\mathbf{w}_b$. As discussed previously, it is acceptable to use a single explicit Runge-Kutta method for this coupled system, including the frame $\mathbf{T}$, but Lie group methods for integrating $\mathbf{T}$ based on the Magnus expansion can also be used. 

We also note that the computation required to get the Coriolis terms in this way is about the same as what is required for the same term using a Newton-Euler sweep, i.e., the integration of a $6\times 1$ vector $\mathbf{a}$ and a $n\times 1$ vector $\mathbf{c}$ along the length. But, whereas the Newton-Euler must separate the computation into a forward and subsequent backward pass, here $\mathbf{c}$ is calculated in a single forward integration of coupled variables. This is convenient as it does not require storing the forward pass solution and evaluating it during the backward pass. Integrating all terms simultaneously using standard ODE packages is straightforward by reshaping the matrices into vectors inside the ODE function.

\section{Recovering the Cosserat Newton-Euler Equilibrium Using the Adjoint Method}

Having derived the GVS dynamic equations of motion from a purely Lagrangian perspective, we now show how the Euler-Lagrange equations themselves produce the continuous Newton-Euler equations (the Cosserat equilibrium ODE's) along the robot. We believe this provides a new perspective on the connection between the two dynamics formulations. In \cite{Ouyoucef2025} the equivalence and duality between the Jacobian-based minimal coordinate form and the projected recursive Newton-Euler form was shown by going in the reverse direction: from the Newton-Euler to the Jacobian-based projection by examining the integral form of the internal wrench field associated with a distribution of applied wrenches. 
Complementing that result, we here show the connection in the forward direction. Specifically, we show that the Newton-Euler equations arise naturally when applying the \emph{adjoint method} to calculate all the terms in the Euler-Lagrange equation. This sheds further light on the mathematical nature of the connection and underpins the algorithmic advancements of future sections.   

There is also a connection between this section and the work of Boyer et al. \cite{Boyer2023} (in an un-discretized, non-GVS context) in which the continuous Newton-Euler equations arise as the co-state equations when the dynamics is defined by an optimal control problem formulated using the Gauss principle of least constraint. The adjoint method is essentially embedded in the optimal control tools used to solve such problems.

The adjoint method, as detailed in Appendix \ref{app:adjoint}, is an efficient way to calculate the gradient of any scalar objective with respect to a vector of parameters, where the objective may be a functional, subject to a set of differential equations. We can observe that the terms in the Euler Lagrange equations
are all computable from the gradient of some scalar function and are thus amenable to calculation via the adjoint method.  First, since $\mathcal{P}_e$ is linear in $\dot{\mathbf{q}}$, we can write
\begin{equation}
\mathcal{Q}_e=\left(\frac{\partial \mathcal{P}_e}{\partial \dot{\mathbf{q}}}\right)^\top
\end{equation}
and observe that the power is a scalar functional of the velocity field, which is governed by the ODE (\ref{eq:velocityODES}). The problem of computing $\mathcal{Q}_e$ thus maps onto the general adjoint method detailed in Appendix \ref{app:adjoint} as follows:  $y=\mathcal{P}_e$, $\mathbf{x}=\mathbf{V}$, $\mathbf{f}=\dot{\bfxi}-\text{ad}_{\bfxi}\mathbf{V}$, $g=\mathbf{w}_b^\top\mathbf{V}$, $G=\mathbf{W}_b^\top\mathbf{V}(L)$, and $\boldsymbol{\theta}=\dot{\mathbf{q}}$. Thus, the gradient can be calculated via the adjoint method as
\begin{equation}
\begin{aligned}
\mathcal{Q}_e=&\int_0^L\boldsymbol{\Phi}^\top \boldsymbol{\lambda}_e ds\\
\text{where} \ \ \      \boldsymbol{\lambda}_e^\prime=&\text{ad}^\top_{\bfxi}\boldsymbol{\lambda}_e-\mathbf{w}_b \ \ \ \text{with}\ \ \ \  \boldsymbol{\lambda}_e(L)=\mathbf{W}_b
\end{aligned}
\end{equation}
Inspecting the form of the ODE above, we can immediately recognize that $\boldsymbol{\lambda}_e(s)$ may be interpreted as the resultant body-frame internal wrench  (which distal material applies to proximal material at $s$) due to the external body-frame wrench distribution $\mathbf{w}_b$ and end wrench $\mathbf{W}_b$. 

The previous integral expression for $\mathcal{Q}_{a}$ in (\ref{eq:Qa}) is reproduced identically by the adjoint method, so we will not repeat it here.  The potential energy gradient and Rayleigh dissipation gradient are trivially produced by the adjoint method as
\begin{equation}
\begin{aligned}
\left(\frac{\partial \mathcal{U}}{\partial {\mathbf{q}}}\right)^\top=&\int_0^L\boldsymbol{\Phi}^\top\mathcal{K}\left(\bfxi-\bfxi^*\right)ds \\
\left(\frac{\partial \mathcal{R}}{\partial \dot{\mathbf{q}}}\right)^\top=&\int_0^L\boldsymbol{\Phi}^\top\mathcal{B}\dot{\bfxi} ds
\end{aligned}
\end{equation}
Finally, the gradients of kinetic energy can each be computed with the adjoint method, leading to
\begin{equation}
\label{eq:Tpartials_adjoint}
\begin{aligned}
\left(\frac{\partial \mathcal{T}}{\partial {\mathbf{q}}}\right)^\top=&\int_0^L\boldsymbol{\Phi}^\top\text{ad}^\top_{\mathbf{V}}\boldsymbol{\lambda} ds \\
\frac{d}{dt}\left(\frac{\partial \mathcal{T}}{\partial \dot{\mathbf{q}}}\right)^\top=&\int_0^L\boldsymbol{\Phi}^\top\dot{\boldsymbol{\lambda}}ds\\
\text{where} \ \ \     \boldsymbol{\lambda}^\prime=\text{ad}^\top_{\bfxi}\boldsymbol{\lambda}-&\mathcal{M}\mathbf{V} \ \ \ \text{with}\ \ \ \  \boldsymbol{\lambda}(L)=\mathbf{0}
\end{aligned}
\end{equation}
By inspection, this $\boldsymbol{\lambda}(s)$ is recognized as the body-frame linear and angular momentum possessed by the section of robot between $s$ and $L$. Its solution is
\begin{equation}
    \boldsymbol{\lambda}(s)=\text{Ad}_{\mathbf{T}(s)}^\top\int_s^L\text{Ad}_{\mathbf{T}}^{-\top}\mathcal{M}\mathbf{V}d\sigma
\end{equation}
Using this and defining $\boldsymbol{\lambda}_{\mathcal{I}}=\text{ad}_{\mathbf{V}}^\top\boldsymbol{\lambda}-\dot{\boldsymbol{\lambda}}$ to unify the two terms, we can derive the ODE governing $\boldsymbol{\lambda}_{\mathcal{I}}$ and write
\begin{equation}
\begin{aligned}
&\left(\frac{d}{dt}\left(\frac{\partial \mathcal{T}}{\partial \dot{\mathbf{q}}}\right)-\frac{\partial \mathcal{T}}{\partial {\mathbf{q}}}\right)^\top=-\int_0^L\boldsymbol{\Phi}^\top\boldsymbol{\lambda}_{\mathcal{I}}ds\\ \\
&\text{where} \ \ \     \boldsymbol{\lambda}^\prime_\mathcal{I}=\text{ad}^\top_{\bfxi}\boldsymbol{\lambda}_\mathcal{I}-\text{ad}^\top_{\mathbf{V}}\mathcal{M}\mathbf{V}+\mathcal{M}\dot{\mathbf{V}} \\
&\text{with}\ \ \ \  \boldsymbol{\lambda}_\mathcal{I}(L)=\mathbf{0}
\end{aligned}
\end{equation}
Here we can recognize that $\boldsymbol{\lambda}_{\mathcal{I}}(s)$ is just the resultant internal wrench at $s$ due to inertial effects. Now defining 
\begin{equation}
\boldsymbol{\Lambda}=\boldsymbol{\lambda}_e+\boldsymbol{\lambda}_{\mathcal{I}}
\end{equation}
as the total internal wrench carried by the robot at $s$, we can use all of the above results to re-write the Euler-Lagrange equations as
\begin{equation}
\label{eq:Newton}
\begin{aligned}
&\int_0^L\boldsymbol{\Phi}^\top\left(\mathcal{K}\left(\bfxi-\bfxi^*\right)+\mathcal{B}\dot{\bfxi}+\sum_{i=1}^k\tau_i\begin{bmatrix}\mathbf{I} \\ \widehat{\mathbf{r}}_i\end{bmatrix}\mathbf{t}_i-\boldsymbol{\Lambda}\right)ds=\mathbf{0}\\
\\
&\text{where} \ \ \     \boldsymbol{\Lambda}^\prime=\mathcal{M}\dot{\mathbf{V}}-\text{ad}^\top_{\mathbf{V}}\mathcal{M}\mathbf{V}+\text{ad}^\top_{\bfxi}\boldsymbol{\Lambda}-\mathbf{w}_b\\
&\text{with}\ \ \ \  \boldsymbol{\Lambda}(L)=\mathbf{W}_b
\end{aligned}
\end{equation}
and in the integral $\tau_i$ is assigned as zero for $s>L_i$. By inspection, we see that the ODE which defines $\boldsymbol{\Lambda}$ is exactly the continuous Newton-Euler equilibrium of a dynamic Cosserat rod (c.f. \cite{Ouyoucef2025}). The Euler-Lagrange equations are then seen as the projection of a residual function onto the basis, where the residual is the difference between the total internal wrench (as defined by the external and inertial loads) and the internal wrench contributions from the constitutive laws and actuation. It is thus clear that the GVS model only approximately enforces the constitutive law and actuation, i.e., 
\begin{equation}
\boldsymbol{\Lambda}\approx\mathcal{K}\left(\bfxi-\bfxi^*\right)+\mathcal{B}\dot{\bfxi}+\sum_{i=1}^k\tau_i\begin{bmatrix}\mathbf{I} \\ \widehat{\mathbf{r}}_i\end{bmatrix}\mathbf{t}_i
\end{equation}
The model solution will not strictly enforce the equality of this relationship, but rather that its residual must be orthogonal to each of the basis functions over $s=0$ to $L$. This fact is sometimes obscured in papers where the relationship is (correctly) stated as an equality in the context of the continuous Cosserat equations before discretization or projection.

\subsection{Choosing the Basis}

The Newton-Euler form immediately suggests an advantageous way to define the basis functions based on the actuator routing design, which has been recognized since the beginning of the GVS model \cite{Renda2020}. Note that in general the $\mathbf{t}_i$ depends nonlinearly on $\bfxi$, but in the $\mathbf{q}=0$ configuration, $\mathbf{t}_i$ can be computed based on $\bfxi^*$, which we denote $\mathbf{t}_i^*$. If there are $k$ tendons, we should have at least $m$ basis functions (or ``modes'') that together capture the linearized static response of the system to each $\mathbf{\tau}_i$. To accomplish this, one can  define the first $k$ basis functions as (up to a scaling constant) 
\begin{equation}
    \varphi_i(s)=-\mathcal{K}^{-1}\begin{bmatrix}\mathbf{I} \\ \widehat{\mathbf{r}}_i\end{bmatrix}\mathbf{t}_i^*
\end{equation}
for $s\leq L_i$, and $\varphi_i(s)=0$ for $s> L_i$ if tendon $i$ terminates at $s=L_i$. Complementary additional basis functions can then be added to the set as desired to account for the inertial effects and external forces. Selection of basis functions is nicely discussed in \cite{Caasenbrood2027b}. To capture the fully nonlinear static response with $m$ modes, implicitly defined basis functions can also be used \cite{Renda2024}.

\section{Alternative Computations for the Mass Matrix}
\label{sec:AlgMassMatrix}

The adjoint method from the previous section can be applied yet more generally for rearranging the dynamics into new forms that offer new avenues for computational savings based on the sparsity of the basis. This includes the mass matrix (covered in this section) and the Coriolis matrix (covered in the next section). In recent related work, we note that Mathew et al.~\cite{Matthew2026} viewed a discretized rod as a chain of pseudo-rigid joints through a Magnus expansion, which then enabled extending the analytical derivatives and efficient computations of rigid-body dynamics \cite{JainRodriguez1993, carpentier2018analytical, Singh2022} to GVS models, including the mass matrix. We here show first that the same efficient mass-matrix structure can be derived from the continuum side, independent of the discretization. This then enables the derivation of a new method for the mass matrix for piecewise GVS models which is the true continuum analog of the Composite Rigid Body Algorithm (CRBA) and brings additional computational benefits.

Motivated by the various transformations in the prior section, we first consider a unifying approach to them.

\begin{lemma}[Transport Theorem]
\label{lemma:transport}
Consider $\SrcA(s)\in \R^{6 \times n}$ and let $\X(s) \in \R^{6 \times n}$ satisfy:
\begin{align}
\X'  & = \SrcA - \ad{\xxi} \X & \X(0) &= \zero \label{eq:transport1}
\end{align}
Then for any $\W: [0,L] \rightarrow \R^{6 \times c}$ and $\W_L \in \R^{6 \times c}$
\[
\int_0^L \X\T \W \,ds  + \X(L)\T \W_L = \int_0^L \SrcA\T\Wc\, ds. 
\]
where $\Wc$ satisfies:
\begin{align}
-\Wc'& = \W - \adT{\xxi} \Wc & \Wc(L) &= \W_L \label{eq:transport2}
\end{align}
\end{lemma}

\begin{IEEEproof}
Apply the adjoint method of the previous section one column at a time to compute \[
\frac{\partial}{\partial \qd} \left[ \int_0^L \qd\T \X\T \W\,ds + \qd\T \X(L)\T \W_L \right]
\] 
The columns of $\Wc$ arise as the co-states in this process.
\end{IEEEproof}

Intuitively, $\X(s)$ in the lemma sums up $\SrcA(\sigma)$ from $\sigma\in [0, s]$, while $\Wc(s)$ sums up $\W(\sigma)$ from $\sigma\in [s,L]$ with the endpoint $\W_L$, with the $\ad{}$ terms in each ODE accounting for coordinate changes. To build comfort with this identity, we note that using $\X = \J$, $\SrcA=\Pphi$, and $\W = \w_b$ with $\W_L=\W_b$, we would recover the Jacobian transpose identity:
\[
\intL \J\T \w_b ds + \J(L)\T \W_b = \intL \Pphi\T \llambda_e ds
\]
from the previous section, where $\llambda_e$ represents the net external wrench from $\w_b$ and $\W_b$ summed distally along the rod.

With this more general result in hand, we can write 
\begin{equation}
\M =  \int_0^L \J\T \cM \J ds = \intL \Pphi\T \G ds \label{eq:M_alt_v1}
\end{equation}
where $\G$ satisfies
\begin{align}
-\G' = \cM \J - \adT{\xxi} \G && \mathbf{G}(L)=\mathbf{0}
\label{eq:Gdef}
\end{align}
The left side of \eqref{eq:M_alt_v1} represents the form used in \cite[Eqn.~(31)]{Renda2018} for forming the mass matrix block by block for piecewise constant strain (PCS) models. Exploiting sparsity of the Jacobians reduces the cost, but leaves the asymptotic complexity at $O(mn^2)$, where $m$ is the total number of integration steps or quadrature points along the rod (see Appendix \ref{sec:complexity}). The right side of \eqref{eq:M_alt_v1} has computational complexity $O(m n^2)$ in general, but can be reduced to $O(m n p)$ for P-GVS models (Table~\ref{tab:complexity}) by taking advantage of spatial sparsity in $\Pphi$, where $p$ is the number of bases per segment.  The right side of \eqref{eq:M_alt_v1} takes the same structure as the revised form in \cite[Eqns.~(34), (35)]{Matthew2026}, which they subsequently re-organize \cite[Eqs.~(36)--(37)]{Matthew2026}. The right-side form also presents opportunity to exploit entry-wise sparsity in $\Pphi$, for example, when each element of the basis only includes strain on one of the six possible components, which is common.  We note that the right-hand side is also obtained by differentiating  (\ref{eq:Newton}) with respect to $\ddot{\mathbf{q}}$, where $\mathbf{G}=-\frac{\partial\boldsymbol{\Lambda}}{\partial \ddot{\mathbf{q}}}$, i.e., forward-mode differentiation of the continuous Newton-Euler form, which is equivalent to building the mass matrix column-by-column using successive Newton-Euler sweeps under unit coordinate accelerations.

\begin{table}[t]
\centering
\caption{Asymptotic cost of computing $\mathbf{M}$}
\label{tab:complexity}
\setlength{\tabcolsep}{4pt}
\begin{tabular}{@{}lccc@{}}
\toprule
Method & P-GVS & PCS & Global \\
 & ($p$ per seg.) & ($p=6$) & ($p=n$) \\
\midrule
Projection via $\int \J\T \cM \J ds$      & $O(m\,n^2)$       & $O(m\,n^2)$  & $O(m\,n^2)$ \\
Lemma~1 via $\int \Pphi\T \G ds $        & $O(m\,n\,p)$      & $O(m\,n)$    & $O(m\,n^2)$ \\
Composite  (Algo.~\ref{alg:composite})  & $O(m\,p^2 + n^2)$ & $O(m + n^2)$ & $O(m\,n^2)$ \\
\bottomrule
\end{tabular}

\vspace{3pt}
\begin{minipage}{\columnwidth}\footnotesize
$n$: number of coordinates; $m$: total integration steps; $p$: bases per segment
\end{minipage}
\end{table}

This last interpretation shows that the right side of \eqref{eq:M_alt_v1}
carries all $n$ columns of $\J$ and $\G$ through both sweeps of the RNEA at every one of the $m$ integration steps. We may wish, however, that the work at each integration step not scale with $n$, instead only paying $O(n^2)$ cost when assembling $\M$, as with a rigid serial chain. In the rigid-body case, the Composite-Rigid-Body Algorithm \cite{Walker82_CRBA,featherstone2008rigid} achieves this cost by accumulating composite inertias in a single inward sweep without computing Jacobians. We now consider whether a continuum analog of the CRBA offers the same benefit, which will require a generalization of the prior Transport Theorem.

\begin{lemma}
\label{lemma:transport_v2}
Consider any $\SrcA(s),\SrcB(s) \in \R^{6 \times n}$ where $\X(s), \Y(s) \in \R^{6 \times n}$ then satisfy: 
\begin{align}
\X'  & = \SrcA - \ad{\xxi} \X & \X(0) &= \zero \\
\Y'  & = \SrcB - \ad{\xxi} \Y & \Y(0) &= \zero
\end{align}
Then, for any $\cG:[0,L] \rightarrow \R^{6 \times 6}$
\begin{align}
\int_0^L \X\T \cG\, \Y \,ds &=  \intL (\SrcA\T \cGc\, \Y + \X\T  \cGc\SrcB ) ds \label{eq:transport_v2_eq1}\\ 
& = \intL \SrcA\T \DrainA \, ds + \left( \intL \SrcB\T \DrainB \,ds \right)\T 
\end{align}
where 
\begin{align}
-\cGc' & = \cG - \adT{\xxi} \cGc - \cGc \ad{\xxi} & \cGc(L) &= \zero \label{eq:gentrans:comp}\\
-\DrainA' &= \cGc \SrcB - \adT{\xxi} \DrainA & \DrainA(L) &= \zero \\
-\DrainB'   &= \cGc\T \SrcA - \adT{\xxi} \DrainB & \DrainB(L) &= \zero
\end{align}
\end{lemma}

Before proceeding with the proof, we note that when we invoke this lemma with $\X=\Y = \J$ and $\cG = \cM$, we will recover a method for the mass matrix, and where $\cGc(s)$ will play the role of the composite inertia of the rod on $[s,L]$.

\begin{IEEEproof}
Inserting $\cG$ from \eqref{eq:gentrans:comp} into the integral and applying integration by parts, we have:
\begin{align}
\intL \X\T \cG \Y &= \intL \X\T ( - \cGc' + \adT{\xxi} \cGc + \cGc \ad{\xxi})\Y ds \\
& = \intL \X\T  (\adT{\xxi} \cGc + \cGc \ad{\xxi})\Y ds     \\ & \phantom{=.....} +\intL ( \X'{}\T \cGc \Y + \X\T \cGc \Y')\,ds \\
& = \intL (\SrcA\T \cGc \Y + \X\T \cGc \SrcB)\, ds \label{eq:two_summands_transport2}
\end{align}

Invoking Lemma~\ref{lemma:transport} for each piece, we then have:
\begin{align}
\intL \X\T \cGc \SrcB\, ds  &=  \intL \SrcA\T \DrainA ds \\
\intL \Y\T \cGc\T \SrcA\, ds  &=  \intL \SrcB\T \DrainB ds 
\end{align}
\end{IEEEproof}

\begin{remark}
Note that, analogous to Lemma~\ref{lemma:transport}, Lemma~\ref{lemma:transport_v2} could also be extended to include a boundary term
\begin{align*}
&\intL \X\T \cG\,\Y\,ds + \X(L)\T \cG_L \Y(L) \\ &~~~~~~~~~~~~~= \intL \big(\SrcA\T \cGc\,\Y + \X\T \cGc\,\SrcB\big)\,ds ,
\end{align*}
via changing the boundary condition $\cGc(L) = \cG_L$ in \eqref{eq:gentrans:comp} and leaving the remaining steps unchanged. This extension could be used to address, for example, a case when there is a rigid payload attached at the end of a continuum manipulator.
\end{remark}

\begin{remark}
Lemmas~\ref{lemma:transport} and \ref{lemma:transport_v2} can be viewed as continuum analogs of many of the restructuring identities for spatial operators developed by Jain and Rodriguez \cite{Jain2011,JainRodriguez1993} in which tip-to-base and base-to-tip propagations are re-arranged using composite quantities.
\end{remark}

Finally, applying the Lemma with $\SrcA=\SrcB=\Pphi$, $\X=\Y = \J$, $\cG = \cM$ we have:

\begin{align}
 \M &= \intL \Pphi\T \F ds + \left(\intL \Pphi\T \F ds\right)\T 
\label{eq:M_alt_v2}
\end{align}
where
\begin{align}
-\cMc'& = \cM - \adT{\xxi} \cMc - \cMc \ad{\xxi} & \cMc(L) &= \zero\\ 
-\F'  & = \cMc \Pphi - \adT{\xxi} \F & \F(L) &= \zero \label{eq:Ftransport}
\end{align}
As written this method requires $O(mn^2)$ computation in general, though, compared to the prior form, it does not require the computation of the Jacobian. In cases when $\Pphi$ is spatially sparse, one need only integrate the rows of $\Pphi(s)\T \F(s)$ for the basis functions that are active at the present $s$ (e.g., only for one block row at a time when considering piecewise constant strain/curvature), which reduces the cost to $O(m n p)$. However, since \eqref{eq:Ftransport} is homogeneous for all distal columns of $\F$, its transport can be simplified to a single transform from segment to segment, representing another opportunity for efficiency gains. 
Appendix \ref{app:EfficientAlgs} details a novel efficient algorithm based on these principles, with a final computational complexity of $O(mp^2+n^2)$ (Table \ref{tab:complexity}).

\begin{remark}
The final formulas in \cite{Matthew2026} lie between our two formulations. In particular \cite[Eq.~(36)]{Matthew2026} represents the case of applying our Lemma \ref{lemma:transport} to only one of the two terms on the right of \eqref{eq:two_summands_transport2}. For the mass matrix, these two terms are transposes of each other, and simplifying both, as in \eqref{eq:M_alt_v2}, is what avoids computing the dense Jacobian, a prerequisite for the segment-level collapse that enables the further simplifications in Appendix \ref{app:EfficientAlgs}.
\end{remark}

\section{Coriolis Factorizations}
\label{sec:coriolis}

Returning to the Lagrangian-derived model form, we now further examine the Coriolis terms. In many applications, it is desirable to factorize the Coriolis terms into a matrix-vector product as 
\begin{equation}
    \mathbf{c}(\mathbf{q},\dot{\mathbf{q}})=\mathbf{C}(\mathbf{q},\dot{\mathbf{q}})\dot{\mathbf{q}}
\end{equation}
where $\mathbf{C}(\mathbf{q},\dot{\mathbf{q}})\in\mathbb{R}^{n\times n}$ is called a \emph{Coriolis matrix}. 
There are infinitely many such \emph{valid} factorizations for $n\ge2$, and the choice has consequences for applications in control. In rigid-link robotics, there has been a recent increase of interest in Coriolis factorizations, their properties, and algorithms for computing them \cite{WensingCoriolis,WensingSlotine,Kim2026,France2026}. Here we quickly summarize the basic definitions around the topic and then apply them to the GVS continuum robot model. 

All valid Coriolis factorizations satisfy the property 
\begin{equation}
\dot{\mathbf{q}}^\top\left(\dot{\mathbf{M}}(\mathbf{q},\dot{\mathbf{q}})-2\mathbf{C}(\mathbf{q},\dot{\mathbf{q}})\right)\dot{\mathbf{q}} =0\ \  \  \ \forall\mathbf{q},\dot{\mathbf{q}}\in\mathbb{R}^n
\end{equation}
due to conservation of energy \cite{WensingSlotine}. However, a subset of the valid factorizations also satisfies a more general property 
\begin{equation}
\boldsymbol{\eta}^\top\left(\dot{\mathbf{M}}(\mathbf{q},\dot{\mathbf{q}})-2\mathbf{C}(\mathbf{q},\dot{\mathbf{q}})\right)\boldsymbol{\eta} = 0\ \ \  \  \ \forall\mathbf{q},\dot{\mathbf{q}},\boldsymbol{\eta}\in\mathbb{R}^n
\end{equation}
This is known as the \emph{passivity property} or the \emph{skew-symmetry property} because it is equivalent to the matrix $\dot{\mathbf{M}}(\mathbf{q},\dot{\mathbf{q}})-2\mathbf{C}(\mathbf{q},\dot{\mathbf{q}})$ being skew-symmetric \cite{WensingSlotine,Lynch,France2026}. This in turn is also equivalent to $\dot{\mathbf{M}}(\mathbf{q},\dot{\mathbf{q}})=\mathbf{C}(\mathbf{q},\dot{\mathbf{q}})+\mathbf{C}^\top(\mathbf{q},\dot{\mathbf{q}})$ due to the symmetry of $\mathbf{M}$. Valid Coriolis matrix definitions that satisfy the passivity property are called \emph{admissible} factorizations, as this property is required in certain controls contexts that rely on it to design and implement controllers \cite{spong}.  There are infinitely many \emph{admissible} factorizations when $n\ge 3$ \cite{WensingSlotine}. Moreover, there is one unique Coriolis factorization equivalent to the classical definition of the Coriolis matrix in terms of the Christoffel symbols:
\begin{equation}
\begin{aligned}
&\left[\mathbf{C}^\star(\mathbf{q},\dot{\mathbf{q}})\right]_{ij}=\sum_k {\Gamma}_{ijk}\dot{q}_k\\
\text{where}\ \ \ 
&{\Gamma}_{ijk}=\frac{1}{2}\left(\frac{\partial{M}_{ij}}{\partial q_k}+\frac{\partial{M}_{ik}}{\partial q_j}-\frac{\partial{M}_{jk}}{\partial q_i}\right)
\end{aligned}
\end{equation}
This unique choice, called the \emph{Christoffel-consistent} Coriolis matrix, satisfies the passivity property and has an additional zero-torsion property that leads to less oscillatory state trajectories during passivity-based control, as shown in \cite{WensingSlotine,Kim2026}. Note that while the form above provides a definition for $\mathbf{C}^\star$, calculation of it via the Christoffel symbols and mass matrix partial derivatives can be burdensome. 

Turning now to our continuum robot Coriolis terms, by inspection, the factored first line of (\ref{eq:cterms}) allows us to identify one valid Coriolis matrix as
\begin{equation}
\label{eq:badC}
\begin{aligned}
\mathbf{C}(\mathbf{q},\dot{\mathbf{q}})=&\int_0^L\mathbf{J}^\top(\mathcal{M}\dot{\mathbf{J}} -\text{ad}^\top_{\mathbf{V}}\mathcal{M}\mathbf{J}) ds
    \end{aligned}
\end{equation}
Indeed, this is exactly the form of the Coriolis matrix most commonly identified after Jacobian-based D'Alembert projection of the Cosserat rod Newton-Euler PDE's (e.g., in \cite{Ouyoucef2025,Li2023,Mishra2025}). 
It is straightforward to show that this factorization does \emph{not} satisfy the passivity property and is thus not admissible for the purposes of passivity-based control:
\begin{equation}
\begin{aligned}
{\mathbf{C}}+{\mathbf{C}}^\top =&\int_0^L  \mathbf{J}^\top\mathcal{M}\dot{\mathbf{J}} -\mathbf{J}^\top\text{ad}^\top_{\mathbf{V}}\mathcal{M}\mathbf{J} \\
&\  + \dot{\mathbf{J}}^\top\mathcal{M}\mathbf{J} - \mathbf{J}^\top\mathcal{M}\text{ad}_{\mathbf{V}}\mathbf{J} ds\neq \dot{\mathbf{M}}
    \end{aligned}
\end{equation}
where the comparison to $\dot{\mathbf{M}}$ is made based on (\ref{eq:Mdot}).

\subsection{Admissible Factorizations}

To obtain an alternative factorization that satisfies the passivity property, we can rewrite the original $\mathbf{c}$ from (\ref{eq:cterms}) as
\begin{equation}
\begin{aligned}
\mathbf{c}(\mathbf{q},\dot{\mathbf{q}})
=&\int_0^L\mathbf{J}^\top(\mathcal{M}\dot{\mathbf{J}}\dot{\mathbf{q}} +\overline{\text{ad}}_{\mathcal{M}\mathbf{V}}\mathbf{V}) ds
    \end{aligned}
\end{equation}
where $\overline{\text{ad}}$ is the unique linear operator satisfying $-\text{ad}^\top_{\mathbf{Y}}\mathbf{X}=\overline{\text{ad}}_{\mathbf{X}}\mathbf{Y}$, which under our linear-first convention takes the form
\begin{equation}    \overline{\text{ad}}_{\mathbf{X}}=-\begin{bmatrix}\mathbf{0} & \widehat{\mathbf{f}} \\ \widehat{\mathbf{f}}  & \widehat{\mathbf{m}}\end{bmatrix} \ \ \ \text{for} \ \ \ \mathbf{X}=\begin{bmatrix}\mathbf{f} \\ \mathbf{m}\end{bmatrix}
\end{equation}
Note that a similar operator and symbol are defined in \cite{WensingSlotine,WensingCoriolis}, and that $\overline{\text{ad}}_{\mathbf{X}}$ is skew-symmetric. This form allows us to identify a different valid Coriolis matrix:
\begin{equation}
\label{eq:admissibleC1}
\begin{aligned}
\mathbf{C}_0(\mathbf{q},\dot{\mathbf{q}})
=&\int_0^L\mathbf{J}^\top(\mathcal{M}\dot{\mathbf{J}}+\overline{\text{ad}}_{\mathcal{M}\mathbf{V}}\mathbf{J}) ds
    \end{aligned}
\end{equation}
It turns out that this factorization is admissible. It satisfies the passivity property as shown: 
\begin{equation}
\begin{aligned}
\mathbf{C}_0+\mathbf{C}_0^\top
=&\int_0^L\mathbf{J}^\top\mathcal{M}\dot{\mathbf{J}}+\mathbf{J}^\top\overline{\text{ad}}_{\mathcal{M}\mathbf{V}}\mathbf{J} \\
&\ \ +\dot{\mathbf{J}}^\top\mathcal{M}\mathbf{J}+\mathbf{J}^\top\overline{\text{ad}}_{\mathcal{M}\mathbf{V}}^\top\mathbf{J}ds = \dot{\mathbf{M}}
    \end{aligned}
\end{equation}
where the second and fourth terms cancel each other due to the skew symmetry of $\overline{\text{ad}}_{\mathcal{M}\mathbf{V}}$.
 
Other valid factorizations can be obtained from the original (\ref{eq:badC}) by adding any matrix which is constructed such that $\dot{\mathbf{q}}$ lies in its null space, thus maintaining validity. While there are infinitely many such constructions, one advantageous one is $\mathbf{J}^\top\mathcal{M}\text{ad}_{\mathbf{V}}\mathbf{J}$, resulting in
\begin{equation}
\label{eq:admissibleC2}
\begin{aligned}
{\mathbf{C}}_1(\mathbf{q},\dot{\mathbf{q}})=&\int_0^L\mathbf{J}^\top(\mathcal{M}\dot{\mathbf{J}} +\mathcal{M}\text{ad}_{\mathbf{V}}\mathbf{J} -\text{ad}^\top_{\mathbf{V}}\mathcal{M}\mathbf{J}) ds
    \end{aligned}
\end{equation}
The new term gets annihilated when multiplied by $\dot{\mathbf{q}}$ because $\mathbf{J}\dot{\mathbf{q}}=\mathbf{V}$ and $\text{ad}_{\mathbf{V}}\mathbf{V}=\mathbf{0}$. We note that this is exactly the Coriolis matrix stated in \cite{Caasenbrood2023,Caasenbrood2022} by analogy to the Coriolis factorization in \cite{Garofalo2013} for rigid-body chains.
The result satisfies passivity as:  
\begin{equation}
\begin{aligned}
{\mathbf{C}}_1+{\mathbf{C}}^\top_1 =&\int_0^L  \mathbf{J}^\top\mathcal{M}\dot{\mathbf{J}} -\mathbf{J}^\top\text{ad}^\top_{\mathbf{V}}\mathcal{M}\mathbf{J}+\mathbf{J}^\top\mathcal{M}\text{ad}_{\mathbf{V}}\mathbf{J} \\
&\  + \dot{\mathbf{J}}^\top\mathcal{M}\mathbf{J} - \mathbf{J}^\top\mathcal{M}\text{ad}_{\mathbf{V}}\mathbf{J}+ \mathbf{J}^\top\text{ad}^\top_{\mathbf{V}}\mathcal{M}\mathbf{J} ds\\
=&\int_0^L \mathbf{J}^\top\mathcal{M}\dot{\mathbf{J}} + \dot{\mathbf{J}}^\top\mathcal{M}\mathbf{J} ds = \dot{\mathbf{M}}
    \end{aligned}
\end{equation}

\begin{remark} Recalling our earlier discussion in Remark \ref{rem:Jdot} below (\ref{eq:Jbdotint}) about the incorrect Jacobian time derivative, we here note an ironic coincidence: if one uses the incorrect $\dot{\mathbf{J}}$ (which omits the $-\text{ad}_{\mathbf{V}}\mathbf{J}$ term) \emph{and} the inadmissible factorization (\ref{eq:badC}), the result is equivalent to using the admissible factorization (\ref{eq:admissibleC2}) with the correct $\dot{\mathbf{J}}$. Conversely, using the incorrect $\dot{\mathbf{J}}$ makes any admissible factorization inadmissible.   
\end{remark}

Another expression of this second admissible factorization can be obtained by expressing it in terms of the spatial Jacobian $\mathbf{J}_s=\text{Ad}_{\mathbf{T}}\mathbf{J}$ and spatially transformed inertial density tensor $\mathcal{M}_s=\text{Ad}_{\mathbf{T}}^{-\top}\mathcal{M}\text{Ad}_{\mathbf{T}}^{-1}$, which yields 
\begin{equation}
\begin{aligned}
\mathbf{C}_1(\mathbf{q},\dot{\mathbf{q}})=&\int_0^L\mathbf{J}_s^\top(\mathcal{M}_s\dot{\mathbf{J}}_s -\text{ad}^\top_{\mathbf{V}_s}\mathcal{M}_s\mathbf{J}_s) ds
    \end{aligned}
\end{equation}
after simplification. In this form we can see that this factorization is analogous to that produced by Equations 9 and 24 in \cite{WensingCoriolis} for rigid-body chains.

The two admissible factorizations identified above can be linearly combined to parameterize a general set of admissible factorizations as
\begin{equation}
\label{eq:admissibleC_general}
\begin{aligned}
{\mathbf{C}}_\alpha&(\mathbf{q},\dot{\mathbf{q}})=(1-\alpha)\mathbf{C}_0+\alpha\mathbf{C}_1\\&\ \ \ \ \ \ \ =\int_0^L\mathbf{J}^\top\mathcal{M}\dot{\mathbf{J}}\\&+\mathbf{J}^\top(\alpha\mathcal{M}\text{ad}_{\mathbf{V}} -\alpha\text{ad}^\top_{\mathbf{V}}\mathcal{M}+(1-\alpha)\overline{\text{ad}}_{\mathcal{M}\mathbf{V}})\mathbf{J} ds
    \end{aligned}
\end{equation}
where $\alpha$ is any real scalar, $\alpha=0$ generates the first admissible factorization, and $\alpha=1$ the second admissible factorization. 

This parameterization is not exhaustive of all admissible factorizations. Starting with any admissible $\mathbf{C}$, say $\mathbf{C}_0$, we can generate any admissible $\mathbf{C}$ by adding some skew-symmetric matrix with $\dot{\mathbf{q}}$ in its nullspace. Thus, for a given $\mathbf{q}$ and $\dot{\mathbf{q}}$, the set of admissible Coriolis matrices can be characterized as
\begin{equation}
\begin{aligned}
\mathfrak{C}_a=\Big\{\mathbf{C}\in\mathbb{R}^{n\times n}\ | \  \mathbf{C}=\mathbf{C}_0(\mathbf{q},\dot{\mathbf{q}})+\mathbf{D},\ \\ \text{where}\ \mathbf{D}^\top=-\mathbf{D}\  \text{and}\  \mathbf{D}\dot{\mathbf{q}}=\mathbf{0}\Big\}
\end{aligned}
\end{equation}
The space of skew-symmetric matrices has dimension $(n^2-n)/2= \binom{n}{2}$, while the condition $\mathbf{D} \qd = \zero$ imposes $n$ constraints. One of the $n$ constraints is redundant due to skew-symmetry providing $\qd\T \mathbf{D} \qd = 0$. Thus, for a given $\mathbf{q}$ and nonzero $\dot{\mathbf{q}}$, $\mathfrak{C}_a$ has an overall dimensionality of $\binom{n}{2} - (n-1) = \binom{n-1}{2}$. This  differs from the $\binom{n}{3}$ in \cite{WensingSlotine} because \cite{WensingSlotine} assumed a given $\q$ only. If the anti-symmetric 3-tensor $\Delta_{ijk}$ reported there is contracted along a given $\qd$, 
the result gives $\binom{n-1}{2}$ degrees of freedom, agreeing with our analysis above.

\subsection{The Unique Christoffel-Consistent Factorization}

While any admissible factorization is preferable to the inadmissible (\ref{eq:badC}), it would be best to find the unique Christoffel-consistent Coriolis factorization because of its torsion-free property \cite{WensingSlotine,Kim2026}. In \cite{WensingSlotine}, it is recognized that in terms of generalized coordinates, the Christoffel-consistent Coriolis matrix can be expressed as  
\begin{equation}
\label{eq:Cdef}
\begin{aligned}
\mathbf{C}^\star(\mathbf{q},\dot{\mathbf{q}})=&\frac{1}{2}\frac{\partial \mathbf{c}(\mathbf{q},\dot{\mathbf{q}})}{\partial \dot{\mathbf{q}}}
    \end{aligned}
\end{equation}
which we prove in Appendix \ref{ChristoffelCFromCqd}.
This gives us a straightforward way to calculate $\mathbf{C}^\star(\mathbf{q},\dot{\mathbf{q}})$ by differentiating (\ref{eq:cterms}), which produces
\begin{equation}
\mathbf{C}^{\star}=\int_0^L \frac{1}{2}\mathbf{J}^\top\left(\mathcal{M}\mathbf{A} -\text{ad}^\top_{\mathbf{V}}\mathcal{M}\mathbf{J}+\overline{\text{ad}}_{\mathcal{M}\mathbf{V}}\mathbf{J}\right)ds
\label{eq:Cstar_v1}
\end{equation}
where we have defined $\mathbf{A}=\frac{\partial\dot{\mathbf{J}}\dot{\mathbf{q}}}{\partial\dot{\mathbf{q}}}$ for notational clarity, which is $6\times n$ and satisfies the ODE
\begin{equation}
    \mathbf{A}^\prime=\ \text{ad}_{\mathbf{V}}\boldsymbol{\Phi}-\text{ad}_{\dot{\bfxi}}\mathbf{J}-\text{ad}_{\boldsymbol{\xi}} \mathbf{A}
\end{equation}
with zero initial condition, which comes from differentiating (\ref{eq:aODE}) with respect to $\dot{\mathbf{q}}$. An integration by parts (see Appendix \ref{app:DerivOfA}) reveals that 
\begin{equation}
\label{eq:A_identity}
\mathbf{A}=2\dot{\mathbf{J}}+\text{ad}_{\mathbf{V}}\mathbf{J}
\end{equation}
Plugging this in, we can rewrite $\mathbf{C}^\star$ as
\begin{equation}
\begin{aligned}
\mathbf{C}^{\star}=\int_0^L& [\mathbf{J}^\top\mathcal{M}\dot{\mathbf{J}}+  \mathbf{J}^\top\mathcal{C}^\star \J] ds
\end{aligned}
\label{eq:Cstar_JMJdot_JCJ}
\end{equation}
where 
\[
\mathcal{C}^\star = \frac{1}{2}\left(\mathcal{M}\text{ad}_{\mathbf{V}} -\text{ad}^\top_{\mathbf{V}}\mathcal{M}+\overline{\text{ad}}_{\mathcal{M}\mathbf{V}}\right)
\]
We can now see by inspection that the Christoffel-consistent Coriolis factorization corresponds to our generalized admissible form (\ref{eq:admissibleC_general}) with $\alpha=\frac{1}{2}$, i.e., the Christoffel-consistent Coriolis matrix is the average of $\mathbf{C}_0$ and $\mathbf{C}_1$. 

Writing this in terms of spatial-frame quantities then gives 
\begin{equation}
\begin{aligned}
\mathbf{C}^{\star}=&\int_0^L \mathbf{J}_s^\top\mathcal{M}_s\dot{\mathbf{J}}_s+\\
&\frac{1}{2}\mathbf{J}^\top_s\left(-\mathcal{M}_s\text{ad}_{\mathbf{V}_s} -\text{ad}^\top_{\mathbf{V}_s}\mathcal{M}_s+\overline{\text{ad}}_{\mathcal{M}_s\mathbf{V}_s}\right)\mathbf{J}_sds
\end{aligned}
\end{equation}
and we recognize this as the continuous analog of the Christoffel-consistent spatial factorization of rigid-body trees from Niemeyer and Slotine \cite{Niemeyer1991} as highlighted in \cite{WensingCoriolis,WensingSlotine}. Note that the body-frame and spatial frame forms differ only by a sign in one term.

Finally, we note that if the entire Coriolis matrix is not needed, but we merely wish to compute an arbitrary Coriolis product $\mathbf{C}^\star(\mathbf{q},\dot{\mathbf{q}})\boldsymbol{\eta}$ (e.g., in passivity-based control) we can integrate the reduced product as 
\begin{equation}
\begin{aligned}
\left(\mathbf{A}\boldsymbol{\eta}\right)^\prime=&\ \text{ad}_{\mathbf{V}}\boldsymbol{\Phi}\boldsymbol{\eta}-\text{ad}_{\dot{\bfxi}}\mathbf{J}\boldsymbol{\eta}-\text{ad}_{\boldsymbol{\xi}} \left(\mathbf{A}\boldsymbol{\eta}\right)\\
\left(\mathbf{C}^{\star}\boldsymbol{\eta}\right)^\prime=&\frac{1}{2}\mathbf{J}^\top\left(\mathcal{M}\left(\mathbf{A}\boldsymbol{\eta}\right) -\text{ad}^\top_{\mathbf{V}}\mathcal{M}\mathbf{J}\boldsymbol{\eta}+\overline{\text{ad}}_{\mathcal{M}\mathbf{V}}\mathbf{J}\boldsymbol{\eta}\right)
    \end{aligned}
\end{equation}

We summarize the procedure for computing the dynamic quantities including the Christoffel-consistent Coriolis matrix in Algorithm \ref{alg:DynCh}.

\begin{algorithm}
\caption{Dynamics with Christoffel Coriolis Matrix}\label{alg:DynCh}
\begin{algorithmic} 
\Procedure{Dynamics\_with\_C}{$\mathbf{q},\dot{\mathbf{q}},\boldsymbol{\tau}$} 
    \State \textbf{integrate} over $s\in[0 \ L]$:
\begin{equation*}
\begin{aligned}
\mathbf{T}^\prime=&\ \mathbf{T}\widehat{\boldsymbol{\xi}}\\
\mathbf{J}^\prime=&\ \boldsymbol{\Phi}-\text{ad}_{\bfxi}\mathbf{J} \\
\mathbf{M}^\prime=&\ \mathbf{J}^\top\mathcal{M}\mathbf{J}\\
\mathbf{A}^\prime=&\ \text{ad}_{\mathbf{V}}\boldsymbol{\Phi}-\text{ad}_{\dot{\bfxi}}\mathbf{J}-\text{ad}_{\boldsymbol{\xi}} \mathbf{A}
\\
\mathbf{C}^{\star\prime}=&\ \frac{1}{2}\mathbf{J}^\top\left(\mathcal{M}\mathbf{A} -\text{ad}^\top_{\mathbf{V}}\mathcal{M}\mathbf{J}+\overline{\text{ad}}_{\mathcal{M}\mathbf{V}}\mathbf{J}\right)\\
\mathcal{Q}_e^\prime=&\ \mathbf{J}^\top\mathbf{w}_b\\
\mathcal{Q}_a^\prime=&\ \sum_{i=1}^k -\tau_i\boldsymbol{\Phi}^\top \begin{bmatrix}\mathbf{I} \\ \widehat{\mathbf{r}}_i\end{bmatrix}
    \frac{\left(\mathbf{r}_i^\prime+[\mathbf{I} \ \ \widehat{\mathbf{r}}_i^\top]\bfxi\right)}
    { \|\mathbf{r}_i^\prime+[\mathbf{I} \ \ \widehat{\mathbf{r}}_i^\top]\bfxi\|}\\
\text{where}&\ \ \bfxi=\ \boldsymbol{\Phi}\mathbf{q} +\bfxi^*, \ \   \dot{\bfxi}=\boldsymbol{\Phi}\dot{\mathbf{q}},\ \ \mathbf{V}=\mathbf{J}\dot{\mathbf{q}}\\  \text{and} \  \ &\tau_i\leftarrow 0\ \text{for}\ s>L_i
\end{aligned}
\end{equation*}
\State \textbf{end integration}
\State \textbf{linear solve (optionally):}\\
\ \ \ \ \ \ \ \ \ $\ddot{\mathbf{q}}=\mathbf{M}^{-1}\left(\mathcal{Q}_e+\mathcal{Q}_a-\mathbf{K}\mathbf{q}-\left(\mathbf{B}+\mathbf{C}^\star\right)\dot{\mathbf{q}}\right)$
\EndProcedure
\end{algorithmic}
\end{algorithm}

\subsection{Alternative Computations for $\mathbf{C}^\star$ using the Adjoint Method }

We now note that the Christoffel-consistent Coriolis matrix can be computed in two alternative forms derived using the adjoint method, mirroring our development of the mass matrix in Sec.~\ref{sec:AlgMassMatrix} and building on our transport identities. 

Applying Lemma~\ref{lemma:transport} to \eqref{eq:Cstar_JMJdot_JCJ} (with $\mathbf{X}=\mathbf{J}$ and $\mathbf{S}_{\mathbf{X}}=\boldsymbol{\Phi}$) we get
\begin{equation}
\Cstar = \intL \Pphi\T \D ds
\end{equation}
where
\begin{align*}
-\D' &= \cM \Jdot + \cCstar \J - \adT{\xxi} \D & \D(L)=\zero 
\end{align*}
Equivalently, applying \eqref{eq:Cdef} to \eqref{eq:Newton} gives the same result and reveals that  $\D = -\frac{1}{2} \frac{\partial \Llambda}{\partial \qd}$. This form is a conceptual mirror of the structure in \cite[Eqn.~(28)]{Matthew2026} modulo a factor of 2, with $\D$ formed via alternative constructions therein. The connection of this result to $\Cstar$ is a new insight herein. Analogous to the benefits noted for the Mass matrix reorganization in \eqref{eq:M_alt_v1}, this form shares the same complexity (Table \ref{tab:complexity_C}).

\begin{table}[t]
\centering
\caption{Asymptotic cost of computing $\Cstar$}
\label{tab:complexity_C}
\setlength{\tabcolsep}{4pt}
\begin{tabular}{@{}lccc@{}}
\toprule
Method & P-GVS & PCS & Global \\
 & ($p$ per seg.) & ($p=6$) & ($p=n$) \\
\midrule
Projection via \eqref{eq:Cstar_v1} or \eqref{eq:Cstar_JMJdot_JCJ}     & $O(m\,n^2)$       & $O(m\,n^2)$  & $O(m\,n^2)$ \\
Lemma~1 via $\int \Pphi\T \D ds $        & $O(m\,n\,p)$      & $O(m\,n)$    & $O(m\,n^2)$ \\
Composite  (Algo.~\ref{alg:Cstar})  & $O(m\,p^2 + n^2)$ & $O(m + n^2)$ & $O(m\,n^2)$ \\
\bottomrule
\end{tabular}

\vspace{3pt}
\begin{minipage}{\columnwidth}\footnotesize
$n$: number of coordinates; $m$: total integration steps; $p$: bases per segment
\end{minipage}
\end{table}

Similar to our development of the CRBA analog for the mass matrix, we can again invoke Lemma \ref{lemma:transport_v2} to derive a continuum generalization of the method presented in \cite{WensingCoriolis} for rigid-body systems, which ultimately yields further computational advantages in the case of P-GVS models. Before proceeding, we note that the ODE for $\Jdot$ in \eqref{eq:Jbdotprime}  includes the body Jacobian itself, which we seek to avoid due to its density. Instead, we use the result from \eqref{eq:remarkable} and the spatial ODE for $\frac{\partial \V}{\partial \q}$ in \eqref{eq:partialVprime} to re-write $\Cstar$ as:
\[
\Cstar=\intL \J\T \cM \frac{\partial \V}{\partial \q} ds  + \intL \J\T ( \cCstar - \cM \ad{\V}) \J ds
\]
For the first piece, we invoke Lemma \ref{lemma:transport_v2} with $\X = \J$, $\SrcA = \Pphi$, $\Y = \frac{\partial \V}{\partial \q}$, $\SrcB = \ad{\V} \Pphi$, and $\cG = \cM$ to obtain:

\[
\intL \J\T \cM \frac{\partial \V}{\partial \q} ds  = \intL (\Pphi\T \Oomega_1 + \F\T \ad{\V} \Pphi) ds
\]
where
\begin{align}
-\Oomega_1' &= \cMc \ad{\V} \Pphi - \adT{\xxi} \Oomega_1  & \Oomega_1(L)  &=\zero
\end{align}

For the second piece, we invoke Lemma \ref{lemma:transport_v2} with $\SrcA = \SrcB=\Pphi$, $\X=\Y=\J$ and $\cG= \cCstar - \cM \ad{\V}$ to arrive at:
\[
\intL \J\T ( \cCstar - \cM \ad{\V}) \J ds = \intL (\Pphi\T \Oomega_2 + \Ppsi\T \Pphi )ds
\]
where
\begin{align}
-\cCc' & = \cCstar - \cM \ad{\V} - \adT{\xxi} \cCc - \cCc \ad{\xxi} & \cCc(L) &= \zero \\
-\Oomega_2' &= \cCc \Pphi -\adT{\xxi} \Oomega_2   & \Oomega_2(L) &= \zero\\  
-\Ppsi'   &= \cCc\T \Pphi - \adT{\xxi} \Ppsi  & \Ppsi(L) &= \zero
\end{align}

Overall, we then have that:
\[
\C^\star = \intL \left[\Pphi\T(\Oomega_1 + \Oomega_2) + (\Ppsi + \adT{\V} \F)\T \Pphi \right]ds
\]

Owing to the fact that $\Oomega_1$ and $\Oomega_2$ show up together, we group them into one term with a combined source, finally giving
\[
\C^\star = \intL \left[\Pphi\T \Oomega + (\Ppsi + \adT{\V} \F)\T \Pphi \right]ds
\]
where
\begin{align}
-\Oomega' = \cCc \Pphi + \cMc \ad{\V} \Pphi - \adT{\xxi}\Oomega \ \ \ \ \ \    \Oomega(L)=\zero
\end{align}
Similar to the adjoint method for the mass matrix, the benefit of this approach arises for spatially sparse bases (e.g., P-GVS), where the integral and the IVP computations can be simplified to only the currently active pieces. This composite algorithm enjoys the same computational complexity as its analog for the mass matrix, as summarized in Table~\ref{tab:complexity_C}. We provide further details and an $O(n^2 + m p^2)$ algorithm for the P-GVS case in Appendix \ref{app:EfficientAlgs}. This algorithm's benefits over the computations in \cite[Eqs.~(26d), (31)--(32)]{Matthew2026} are analogous to those for the mass matrix.

\subsection{Hamiltonian Dynamics}

The Christoffel-consistent Coriolis matrix is also useful in Hamiltonian dynamics models. For completeness, we briefly provide the Hamiltonian form of the dynamics, which can be generated from the Lagrangian dynamics by a change of variables. The generalized momentum is defined as
\begin{equation}
\boldsymbol{\mu}=\left(\frac{\partial\mathcal{T}}{\partial \dot{\mathbf{q}}}\right)^\top=\mathbf{M}(\mathbf{q})\dot{\mathbf{q}}
\end{equation}
Based on this, the Euler-Lagrange equations can be re-written as a pair of first-order ODE's: 
\begin{equation}
\begin{aligned}
\dot{\mathbf{q}}=&\mathbf{M}^{-1}(\mathbf{q})\boldsymbol{\mu}\\
        \dot{\boldsymbol{\mu}}=&\left(\frac{\partial\mathcal{T}}{\partial{\mathbf{q}}}\right)^\top-{\mathbf{B}}\dot{\mathbf{q}}-{\mathbf{K}}\mathbf{q}+\mathcal{Q}(\mathbf{q})
\end{aligned}
\end{equation}
The gradient of $\mathcal{T}$ with respect to $\mathbf{q}$ is already given by the integral expression in (\ref{eq:partial Tq}), which requires $\dot{\mathbf{J}}$. However, it can be more efficiently computed using the adjoint method, as detailed in (\ref{eq:Tpartials_adjoint}). Furthermore, because $\dot{\mathbf{M}}=\mathbf{C}+\mathbf{C}^\top$ for any admissible $\mathbf{C}$, it turns out that 
\begin{equation}
\begin{aligned}
\left(\frac{\partial\mathcal{T}}{\partial{\mathbf{q}}}\right)^\top=\mathbf{C}^\top(\mathbf{q},\dot{\mathbf{q}})\dot{\mathbf{q}}
\end{aligned}
\end{equation}
for any admissible $\mathbf{C}(\mathbf{q},\dot{\mathbf{q}})$, including $\mathbf{C}^\star$. 
Thus, we can use all the same computations of $\mathbf{C}^\star$ detailed above in an implementation of the Hamiltonian dynamics. The Hamiltonian form is useful in various contexts, such as energy-shaping control \cite{Caasenbrood2022} and disturbance observers \cite{Fu2018}.

\subsection{Implicit Time Integration}
 
Finally, we note that the Christoffel-consistent Coriolis matrix facilitates implicit integration methods because of its unique relationship to the linearization of the model equations. 
Due to the particular definition of the Christoffel-consistent Coriolis matrix, $\mathbf{c}(\mathbf{q},\dot{\mathbf{q}})$ can be linearized with respect to $\dot{\mathbf{q}}$  about some nominal velocity $\bar{\dot{\mathbf{q}}}$ as
\begin{equation}
\begin{aligned}
    \mathbf{c}(\mathbf{q},\dot{\mathbf{q}})\approx&\mathbf{c}(\mathbf{q},\bar{\dot{\mathbf{q}}})+\left.\frac{\partial \mathbf{c}(\mathbf{q},\dot{\mathbf{q}})}{\partial\dot{\mathbf{q}}}\right|_{\dot{\mathbf{q}}=\bar{\dot{\mathbf{q}}}}\left(\dot{\mathbf{q}}-\bar{\dot{\mathbf{q}}}\right)\\
\approx&\mathbf{C}^\star({\mathbf{q}},\bar{\dot{\mathbf{q}}})\left(2\dot{\mathbf{q}}-\bar{\dot{\mathbf{q}}}\right)
    \end{aligned}
\end{equation}
This fully linearizes the velocity dependence in the dynamic equations, facilitating Newton or Quasi-Newton steps in the resolution of nonlinear equations created by an implicit time integration scheme. A full linearization of the model equations (i.e., with respect to $\mathbf{q}$ as well as $\dot{\mathbf{q}}$) can be obtained by propagating the $\mathbf{q}$ derivatives through the Newton-Euler equations, as done in \cite{Matthew2026}. This enables full Newton steps to be taken, but it comes at the cost of additional integrations and an additional linear solve for the nominal $\ddot{\mathbf{q}}$.

\section{Passivity-Based Control Example}

We now illustrate the effects of using different Coriolis matrices in classic passivity-based control \cite{spong} on a continuum robot using the Lagrangian model. First, let us re-state the Euler-Lagrange model form:
\begin{equation}
\begin{aligned}
    {\mathbf{M}}(\mathbf{q})\ddot{\mathbf{q}}+
    {\mathbf{C}}(\mathbf{q},\dot{\mathbf{q}})\dot{\mathbf{q}}+{\mathbf{K}}\mathbf{q}+{\mathbf{B}}\dot{\mathbf{q}}=\mathcal{Q}_e(\mathbf{q})+\mathbf{S}(\mathbf{q})\boldsymbol{\tau}
    \end{aligned}
\end{equation}
where $\boldsymbol{\tau}=[\tau_1\ \tau_2\dots \tau_k]^\top$ and $\mathbf{S}(\mathbf{q})\in\mathbb{R}^{n\times k}$ is the actuation matrix as previously derived. In a fully actuated model, the number of basis functions $n$ equals the number of actuators $k$, and $\mathbf{S}(\mathbf{q})$ is a square matrix. For simplicity and continuity with results for rigid-link robots, we will use a fully actuated model in this illustration, but we note that extension to underactuated models is possible through a transformation to collocated form \cite{Pucci2015,Pustina2023,pustina2026}.
We further assume that the basis functions are chosen such that $\mathbf{S}(\mathbf{q})$ is full rank for any dynamic configuration the robot encounters. To track a desired dynamic configuration trajectory $\mathbf{q}_d(t)$,       
a passivity-based control law is formulated as in \cite{spong}:
\begin{equation}
\begin{aligned}
\boldsymbol{\tau}=\mathbf{S}^{-1}(\mathbf{q})\big(&{\mathbf{M}}(\mathbf{q})\boldsymbol{\alpha}+
    {\mathbf{C}}(\mathbf{q},\dot{\mathbf{q}})\boldsymbol{\eta}-\boldsymbol{\Gamma}_1\boldsymbol{\gamma}\\&+{\mathbf{B}}\dot{\mathbf{q}}+{\mathbf{K}}\mathbf{q}-\mathcal{Q}_e(\mathbf{q})\big)
    \end{aligned}
\end{equation}
where
\begin{equation}
\begin{aligned}
\boldsymbol{\alpha}=&\ddot{\mathbf{q}}_d-\boldsymbol{\Gamma}_2(\dot{\mathbf{q}}-\dot{\mathbf{q}}_d) \\
\boldsymbol{\eta}=& \dot{\mathbf{q}}_d-\boldsymbol{\Gamma}_2(\mathbf{q}-\mathbf{q}_d) \\
\boldsymbol{\gamma}=&\dot{\mathbf{q}}-\boldsymbol{\eta}= \dot{\mathbf{q}}-\dot{\mathbf{q}}_d+\boldsymbol{\Gamma}_2(\mathbf{q}-\mathbf{q}_d)
    \end{aligned}
\end{equation}
and $\boldsymbol{\Gamma}_1$ and $\boldsymbol{\Gamma}_2$ are chosen positive definite gain matrices. This law is also the certainty equivalence portion of the adaptive control design in \cite{slotine1987adaptive}.
The control law creates a closed loop system governed by
\begin{equation}
\begin{aligned}
    {\mathbf{M}}(\mathbf{q})\dot{\boldsymbol{\gamma}}+
    {\mathbf{C}}(\mathbf{q},\dot{\mathbf{q}})\boldsymbol{\gamma}+\boldsymbol{\Gamma}_1\boldsymbol{\gamma}=\mathbf{0}
    \end{aligned}
\end{equation}
which converges to $\boldsymbol{\gamma}=\mathbf{0}$ (a stable dynamic that then drives trajectory error to zero) due to the passivity property of $\mathbf{M}$ and $\mathbf{C}$. While any admissible $\mathbf{C}$ can be used, different choices of $\mathbf{C}$ will result in different coordinate paths to $\boldsymbol{\gamma}=\mathbf{0}$.

\begin{figure}[t]
    \centering    \includegraphics[width=\columnwidth]{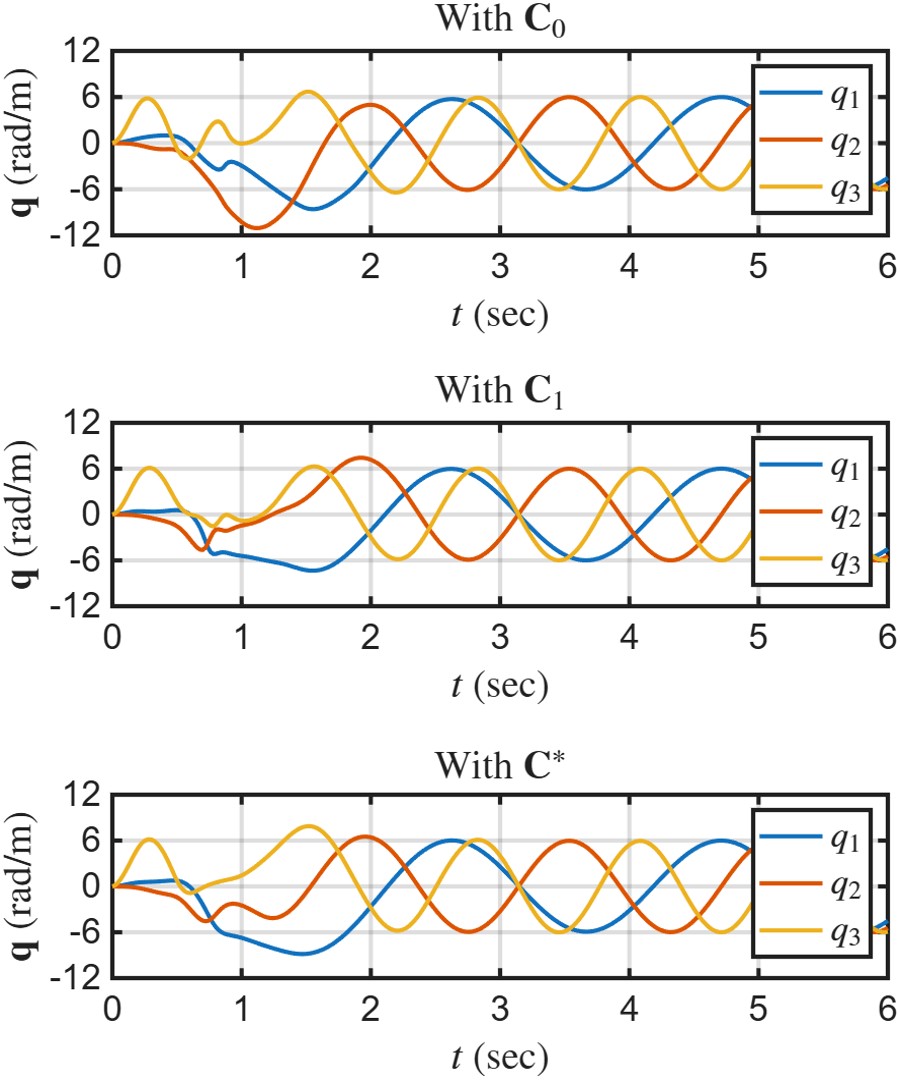}
    \caption{The trajectories converge to the desired trajectories in a short amount of time, but the $\mathbf{C}^\star$ trajectory looks smoother during the early convergence period, with less potential for exciting high-frequency dynamics.}
    \label{fig:Q_fig}
\end{figure}

\begin{figure}[t]
    \centering
\includegraphics[width=\columnwidth]{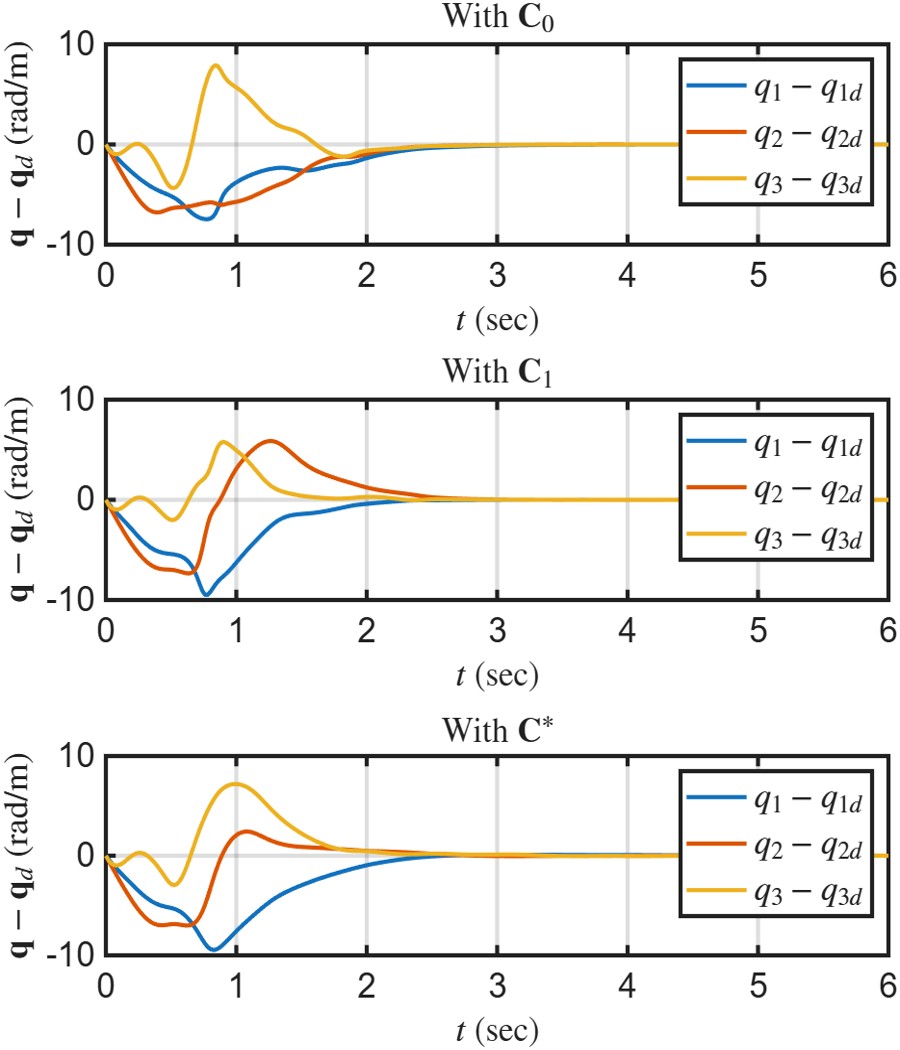}
    \caption{Trajectory error converges to zero on similar time scales, but the $\mathbf{C}^\star$ error plot is smoother.}
    \label{fig:Err_fig}
\end{figure}

\subsection{Example Manipulator and Trajectory}

 We consider an example manipulator with three actuation tendons and two segments. The robot structure is a tube with $50$~mm outer radius, 10~mm wall thickness, and $L=1$~m length, with $E=100$~kPa (modeling soft silicone), and 0.3 Poisson's ratio. Tendons 1 and 2 have body-frame locations $\mathbf{r}_1=[0\ 50\ 0]^\top$mm, $\mathbf{r}_2=[50\ 0\ 0]^\top$mm and terminate at $s=0.5$~m, while tendon 3 has location $\mathbf{r}_3=[50\ 0\ 0]^\top$mm and terminates at $s=1$~m. Constant-curvature basis functions are chosen as 
\begin{equation}
\begin{aligned}
    \varphi_1(s)=& \left\{ \begin{matrix} [0\ 0\ 0\ 1\ 0\ 0]^\top && \text{for}\ s\leq L/2\\
    [0\ 0\ 0\ 0\ 0\ 0]^\top && \text{for}\ s>L/2 \end{matrix} \right.  \\ 
    \varphi_2(s)=& \left\{ \begin{matrix} [0\ 0\ 0\ 0\ 1\ 0]^\top && \text{for}\ s\leq L/2\\
    [0\ 0\ 0\ 0\ 0\ 0]^\top && \text{for}\ s>L/2 \end{matrix} \right.\\
        \varphi_3(s)=& \left\{ \begin{matrix} [0\ 0\ 0\ 0\ 0\ 0]^\top && \text{for}\ s\leq L/2\\
    [0\ 0\ 0\ 0\ 1\ 0]^\top && \text{for}\ s>L/2 \end{matrix} \right.
\end{aligned}
\end{equation}
While the true underactuated response of the structure will undoubtedly include other significant modes, the purpose of this example is to illustrate the effect of Coriolis matrix choices in a simplified toy problem.  A desired coordinate-space dynamic trajectory is defined as
\begin{equation}
    \mathbf{q}_d=6[\sin(3t)\ \ \sin(4t)\ \ \sin(5t)]^\top
\end{equation}
and the control gain matrices are defined as $\boldsymbol{\Gamma}=\text{diag}([3 \ 3\ 3])$ and $\mathbf{G}=\text{diag}([0.03 \ 0.03\ 0.03])$. In this example, standard $4^{th}$-order Runge-Kutta (RK4) was used for integration in both $s$ and $t$, implemented in C++. At a simulation time-step of $\Delta t=0.05$ seconds, the simulation took 0.82 ms/step totaling 0.16 seconds to simulate 10 seconds of motion.

\subsection{Results}

\begin{figure}[t]
    \centering
    \includegraphics[width=\columnwidth]{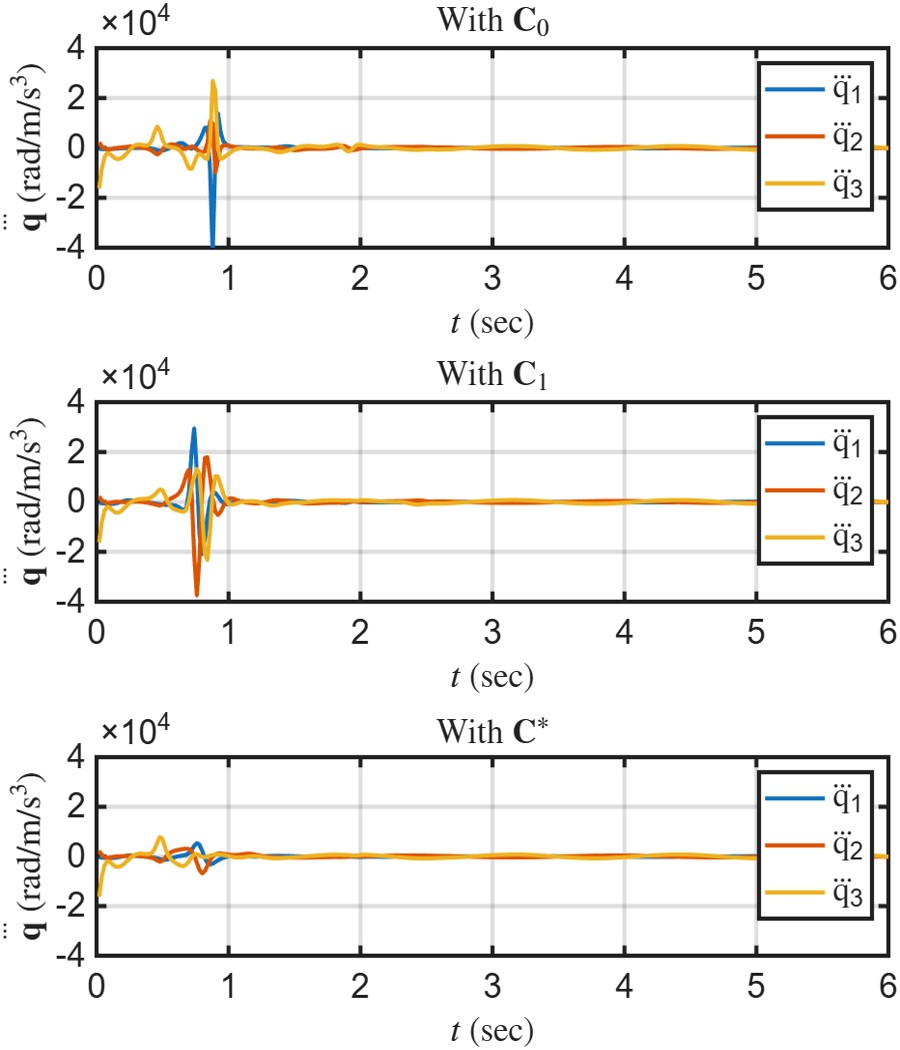}
    \caption{The coordinate jerk plots show that the Christoffel-consistent Coriolis matrix produces a smoother trajectory with less jerk.}
    \label{fig:Jerk_fig}
\end{figure}

The coordinate response and its error over time can be seen in the plots in Figures \ref{fig:Q_fig} and \ref{fig:Err_fig} for cases where the passivity-based control law used $\mathbf{C}_0$ (top), $\mathbf{C}_1$ (middle), and $\mathbf{C}^\star$ (bottom). All trajectories quickly approach zero error, but the $\mathbf{C}_0$ and $\mathbf{C}_1$ trajectories are not as smooth, as also evidenced by the plot of the coordinate jerk over time, shown in Figure \ref{fig:Jerk_fig}. The max jerk of the $\mathbf{C}_0$ and $\mathbf{C}_1$ trajectories is about 400\% higher than that of the $\mathbf{C}^\star$ trajectory, and oscillations with higher frequency content can be seen in Figures  \ref{fig:Q_fig} and \ref{fig:Err_fig}. The actuator effort required by the three controllers paints a similar picture, with the $\mathbf{C}_1$ controller requiring about twice the max actuation effort. This example adds to the evidence from recent rigid-body work \cite{WensingSlotine,Kim2026} showing that admissible factorizations should be used cautiously, and that the Christoffel-consistent factorization is advantageous for producing the smoothest control responses without exciting higher-frequency dynamics.  As explored in \cite{WensingSlotine}, this is due to the torsion-free property of the Christoffel factorization which limits the ``twisting'' of the coordinate trajectories within level sets of a Lyapunov function for the closed-loop system.

\begin{figure}[t]
    \centering
\includegraphics[width=\columnwidth]{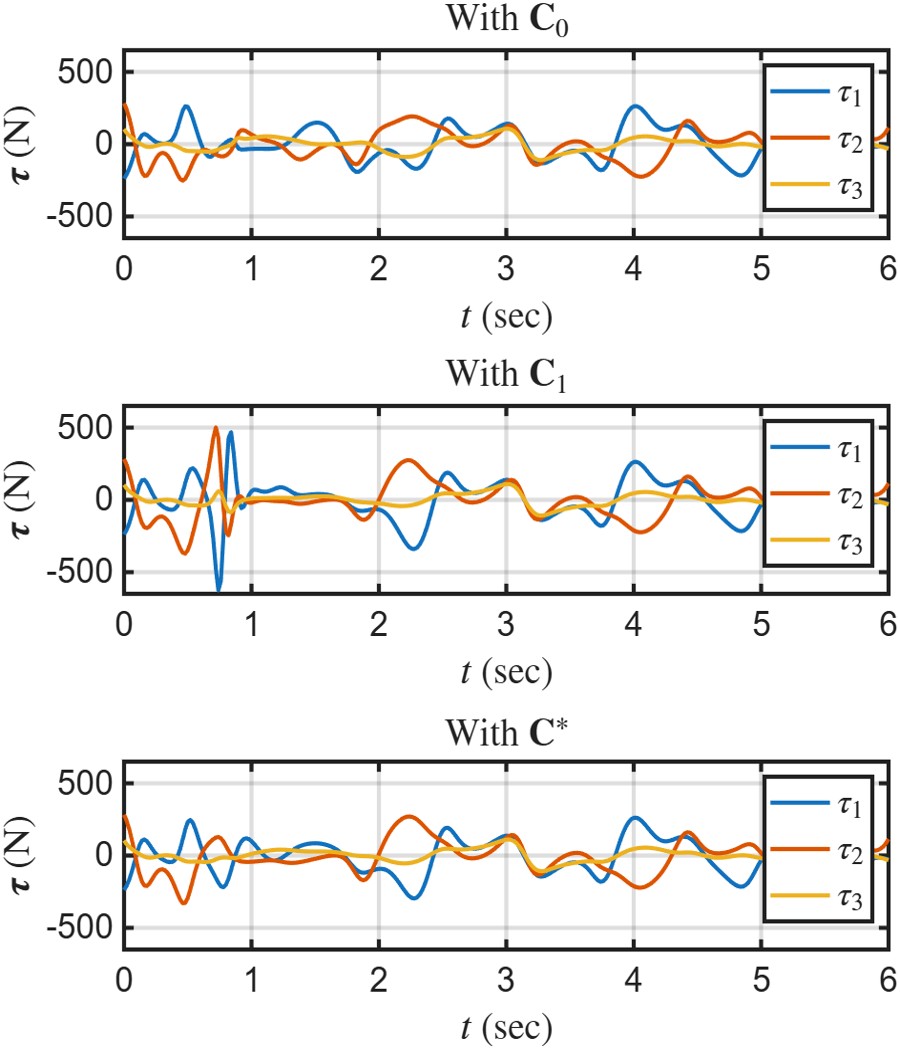}
    \caption{The maximum controller effort required is similar with $\mathbf{C}_0$ and $\mathbf{C}^\star$, while more effort is required with $\mathbf{C}_1$. }
    \label{fig:Tau_fig}
\end{figure}

\section{Conclusion}

In this paper we have collected a set of results that illuminate the mathematical structures within continuum robot dynamics and make connections between disparate approaches. We first obtained the GVS dynamics equations from a purely Lagrangian approach and showed that the continuous Newton-Euler Cosserat equilibrium arises naturally from them in the context of adjoint method computations. An adjoint-method-derived transport theorem then led to new computational schemes for the GVS mass matrix and Coriolis matrix that are the true continuum extensions of leading methods in rigid-body dynamics computation. We also identified the Christoffel-consistent Coriolis matrix for GVS models and shed light on its advantages for control, versus the existing published Coriolis matrices. Together, these developments strengthen the theoretical foundation of continuum robot dynamics and provide directions for future research. Specifically, passivity-based control, which has already begun to be explored, should be further spurred by this research, and future computational improvements may be possible by applying our adjoint method lemmas in new contexts.

\bibliographystyle{IEEEtran}
\bibliography{references}

\appendices

\section{Derivation of the Adjoint Method}
\label{app:adjoint}

Suppose we have a scalar quantity of interest $y$ that is expressed as a functional of some continuous vector function $\mathbf{x}(s):\mathbb{R}\rightarrow\mathbb{R}^{n_x}$ on $s\in[0\ L]$:
\begin{equation}
y=G(\mathbf{x}_L)+\int_0^L g\left(\mathbf{x}(s),\boldsymbol{\theta}\right)ds
\end{equation}
where $\mathbf{x}_L=\mathbf{x}(L)$, and $\boldsymbol{\theta}\in\mathbb{R}^{n_\theta}$ is a vector of parameters. Now further suppose that $\mathbf{x}(s)$ is governed by a first-order ODE that also depends on $\boldsymbol{\theta}$:
\begin{equation}
\mathbf{x}^\prime=\mathbf{f}(\mathbf{x},\boldsymbol{\theta},s) \ \ \ \text{with}\ \ \ \mathbf{x}(0)=\mathbf{x}_0
\end{equation}
We would like to form the gradient of $y$ with respect to $\boldsymbol{\theta}$, in other words
\begin{equation}
\frac{d y}{d \boldsymbol{\theta}}=\frac{\partial G}{\partial \mathbf{x}_L}\frac{\partial \mathbf{x}_L}{\partial \boldsymbol{\theta}}+\int_0^L \frac{\partial g}{\partial \mathbf{x} }\frac{\partial \mathbf{x}}{\partial\boldsymbol{\theta}}+\frac{\partial g}{\partial\boldsymbol{\theta}}ds
\end{equation}
where the gradient (derivative of a scalar with respect to a vector) is taken to be a row vector. In a direct method, computing the $n_x\times n_\theta$ matrix $\partial \mathbf{x} /\partial\boldsymbol{\theta}$ everywhere on the interval will be computationally burdensome if $n_\theta$ or $n_x$ is large, as it is similar to integrating the main $n_x\times 1$ ODE $n_\theta$ times, and then computing the integral for the $1\times n_\theta$ gradient. 

The \emph{adjoint method} provides an alternative way to compute the gradient which is more efficient when $n_x>n_\theta$. We first form a new functional, which is the main functional augmented by a Lagrange-multiplier function times the ODE residual:
\begin{equation}
\tilde{y}=G(\mathbf{x}_L)+\int_0^L g(\mathbf{x}(s),\boldsymbol{\theta})+\boldsymbol{\lambda}^\top(
\mathbf{f}(\mathbf{x},\boldsymbol{\theta},s)-\mathbf{x}^\prime)ds
\end{equation}
where $\boldsymbol{\lambda}(s):\mathbb{R}\rightarrow\mathbb{R}^{n_x}$. Note that if we enforce that the ODE is satisfied everywhere, then $y=\tilde{y}$, the gradient of $\tilde{y}$ is equal to the gradient of $y$ itself, and we are free to define $\boldsymbol{\lambda}$ in any advantageous way. 

Taking the gradient of $\tilde{y}$ then gives
\begin{equation}
\begin{aligned}
\frac{d\tilde{y}}{d\boldsymbol{\theta}}=&\frac{\partial G}{\partial \mathbf{x}_L}\frac{\partial \mathbf{x}_L}{\partial \boldsymbol{\theta}}
+\int_0^L \frac{\partial g}{\partial\mathbf{x}}\frac{d\mathbf{x}}{d\boldsymbol{\theta}}+\frac{\partial g}{\partial\boldsymbol{\theta}}\\
&+\boldsymbol{\lambda}^\top\left(
\frac{\partial\mathbf{f}}{\partial\mathbf{x}}\frac{d\mathbf{x}}{d\boldsymbol{\theta}}
+\frac{\partial\mathbf{f}}{\partial\boldsymbol{\theta}}-\frac{d}{ds}\left(\frac{d\mathbf{x}}{d\boldsymbol{\theta}}\right)\right)ds\\
=&\frac{\partial G}{\partial \mathbf{x}_L}\frac{\partial \mathbf{x}_L}{\partial \boldsymbol{\theta}}
+\int_0^L \boldsymbol{\lambda}^\top\frac{\partial\mathbf{f}}{\partial\boldsymbol{\theta}}+\frac{\partial g}{\partial\boldsymbol{\theta}}\\
&+ \left(\frac{\partial g}{\partial\mathbf{x}}+\boldsymbol{\lambda}^\top
\frac{\partial\mathbf{f}}{\partial\mathbf{x}}-\boldsymbol{\lambda}^\top\frac{d}{ds}\right)\frac{d\mathbf{x}}{d\boldsymbol{\theta}}ds
\end{aligned}
\end{equation}
The last term can be integrated by parts as follows
\begin{equation}
\int_0^L-\boldsymbol{\lambda}^\top \frac{d}{ds}\frac{d\mathbf{x}}{d\boldsymbol{\theta}}ds=-\boldsymbol{\lambda}^\top\left.\frac{d\mathbf{x}}{d\boldsymbol{\theta}} \right|^L_0+\int_0^L\frac{d\boldsymbol{\lambda}^\top}{ds}\frac{d\mathbf{x}}{d\boldsymbol{\theta}}ds
\end{equation}
so that the gradient becomes
\begin{equation}
\begin{aligned}
\frac{d\tilde{y}}{d\boldsymbol{\theta}}
=&
\left(\frac{\partial G}{\partial \mathbf{x}_L}-\boldsymbol{\lambda}^\top_L\right)\frac{d\mathbf{x}_L}{d\boldsymbol{\theta}}
\\
&+\int_0^L \boldsymbol{\lambda}^\top\frac{\partial\mathbf{f}}{\partial\boldsymbol{\theta}}+
\frac{\partial g}{\partial\boldsymbol{\theta}}\\
&+
\left(\frac{\partial g}{\partial \mathbf{x}}+\boldsymbol{\lambda}^\top
\frac{\partial\mathbf{f}}{\partial\mathbf{x}}+\frac{d \boldsymbol{\lambda}^\top}{ds}\right)\frac{d\mathbf{x}}{d\boldsymbol{\theta}}ds
\end{aligned}
\end{equation}
We can then annihilate the unknowns $d\mathbf{x}/d\boldsymbol{\theta}$ and $d\mathbf{x}_L/d\boldsymbol{\theta}$ by choosing to define $\boldsymbol{\lambda}$ as the solution to the ODE
\begin{equation}
    \boldsymbol{\lambda}^\prime=-\left(\frac{\partial \mathbf{f}}{\partial \mathbf{x}}\right)^\top\boldsymbol{\lambda}-\left(\frac{\partial {g}}{\partial \mathbf{x}}\right)^\top\ \ \ \ \text{with}\ \ \ \  \boldsymbol{\lambda}_L=\frac{\partial G}{\partial \mathbf{x}_L}
\end{equation}
The gradient is then computable from the solution by integrating
\begin{equation}
\begin{aligned}
\frac{d {y}}{d\boldsymbol{\theta}}
=&\int_0^L \boldsymbol{\lambda}^\top\frac{\partial\mathbf{f}}{\partial\boldsymbol{\theta}}+\frac{\partial g}{\partial\boldsymbol{\theta}}ds
\end{aligned}
\end{equation}
We can observe that the Lagrange multiplier ODE is size $n_x\times 1$, and there is one subsequent integral of size $1\times n_\theta$, whereas the direct method of gradient computation is equivalent to computing $n_\theta$ ODE systems of size $n_x\times 1$ and also evaluating the subsequent $1\times n_\theta$ integral.

\section{Derivation of $\mathbf{A}=2\dot{\mathbf{J}}+\text{ad}_{\mathbf{V}}\mathbf{J}$}
\label{app:DerivOfA}

Beginning with (\ref{eq:Jdqd}), we have
\begin{equation}
\begin{aligned}
\mathbf{A}=&\frac{\partial\dot{\mathbf{J}}\dot{\mathbf{q}}}{\partial\dot{\mathbf{q}}}=\frac{\partial}{\partial\dot{\mathbf{q}}}\left(
\text{Ad}^{-1}_{\mathbf{T}(s)}\int_0^s\text{Ad}_{\mathbf{T}}\text{ad}_{\mathbf{V}}\dot{\bfxi} d\sigma\right)\\=&
\text{Ad}^{-1}_{\mathbf{T}(s)}\int_0^s\text{Ad}_{\mathbf{T}}\left(\text{ad}_{\mathbf{V}}\boldsymbol{\Phi}-\text{ad}_{\dot{\bfxi}}\mathbf{J}\right) d\sigma\\
=&\text{Ad}^{-1}_{\mathbf{T}(s)}\int_0^s\text{Ad}_{\mathbf{T}}\left(\text{ad}_{\mathbf{V}}\boldsymbol{\Phi}+\dot{\mathbf{J}}^\prime+\text{ad}_{\bfxi}\dot{\mathbf{J}}\right) d\sigma
\end{aligned}
\end{equation}
where we have used (\ref{eq:Jbdotprime}) to sub in for $\text{ad}_{\dot{\bfxi}}\mathbf{J}$. The term involving $\dot{\mathbf{J}}^\prime$ can be integrated by parts as
\begin{equation}
\begin{aligned}
\int_0^s\text{Ad}_{\mathbf{T}}\dot{\mathbf{J}}^\prime d\sigma=\text{Ad}_{\mathbf{T}}\dot{\mathbf{J}}-\int_0^s\text{Ad}_{\mathbf{T}}\text{ad}_{\bfxi}\dot{\mathbf{J}} d\sigma
\end{aligned}
\end{equation}
Plugging this back in to the above, we get
\begin{equation}
\begin{aligned}
\mathbf{A}
=&\dot{\mathbf{J}}-\text{Ad}_{\mathbf{T}}^{-1}\int_0^s\text{Ad}_{\mathbf{T}}\text{ad}_{\bfxi}\dot{\mathbf{J}} d\sigma\\
&+\text{Ad}^{-1}_{\mathbf{T}}\int_0^s\text{Ad}_{\mathbf{T}}\left(\text{ad}_{\mathbf{V}}\boldsymbol{\Phi}+\text{ad}_{\bfxi}\dot{\mathbf{J}}\right) d\sigma
\end{aligned}
\end{equation}
Noting that the $\text{ad}_{\bfxi}\dot{\mathbf{J}}$ terms now cancel, and plugging in the definition of $\dot{\mathbf{J}}$ from (\ref{eq:Jbdotint}), we get
\begin{equation}
\mathbf{A}=2\dot{\mathbf{J}}+\text{ad}_{\mathbf{V}}\mathbf{J}
\end{equation}
We note that this implies a similar result for the respective spatial frame quantities, yielding
\begin{equation}
\mathbf{A}_s:=\frac{\partial(\dot{\mathbf{J}}_s\dot{\mathbf{q}})}{\partial\dot{\mathbf{q}}}=2\dot{\mathbf{J}}_s-\text{ad}_{\mathbf{V}_s}\mathbf{J}_s
\end{equation}

\section{Efficient Algorithms for $\M$ and $\Cstar$ for Segment-local bases}
\label{app:EfficientAlgs}

\begin{algorithm}[t]
\caption{CRBA for Segment-Local GVS Models}\label{alg:composite}
\begin{algorithmic}[1]          
\setlength{\itemsep}{2pt}  
\Procedure{CRBA}{$\mathbf{q}$}
  \State $\cMc(L) = \zero$
  \For{$i = 1,\dots,N$}
    \State $\J_i(s_{i-1}) = \zero$
    \State $\Hom_i(s_{i-1}) = \mathbf{I}$
    \State $\J_i' = \Pphi_i - \ad{\xxi} \J_i$ for $s:  s_{i-1}\uparrow s_i$ 
    \State $\Hom_i' = \Hom_i \hat{\xxi}$  for $s:  s_{i-1}\uparrow s_i$ 
  \EndFor

  \For{$i = N,\dots,1$}
    \State $\M_{i, i+1:N} = \J_i(s_i)\T \F_{i+1:N}(s_i)$
    \State $\M_{i+1:N, i} = \M_{i,i+1:N}\T$
    \State $\F_{i+1:N}(s_{i-1}) = \AdT{\Hom_i(s_i)^{-1}} \F_{i+1:N}(s_i)$
    \State $\F_i(s_i) = \zero$  \vspace{1pt}
    \State $-\cMc' = \cM - \adT{\xxi}\cMc - \cMc \ad{\xxi}$ for $s: s_i \downarrow s_{i-1}$ \vspace{1pt}
    \State $-\F_i' = \cMc\Pphi_i - \adT{\xxi} \F_i$ for $s : s_i \downarrow s_{i-1}$ \vspace{1pt}
    \State $\M_{ii} = \int_{s_{i-1}}^{s_i} \Pphi_i\T \F_i ds$ \vspace{1pt}
    \State $\M_{ii} = \M_{ii} + \M_{ii}\T$
  \EndFor
\State \Return $\mathbf{M}$
\EndProcedure
\end{algorithmic}
\end{algorithm}

\subsection{Method for $\M$}

Recalling the key equations from the main text: 
\begin{align}
 \M &= \intL \Pphi\T \F ds + \left(\intL \Pphi\T \F ds\right)\T 
\end{align}
where
\begin{align}
-\cMc'& = \cM - \adT{\xxi} \cMc - \cMc \ad{\xxi} & \cMc(L) &= \zero\\ 
-\F'  & = \cMc \Pphi - \adT{\xxi} \F & \F(L) &= \zero \label{eq:Ftransport_app}
\end{align}
We consider these in the context of P-GVS models. 

In this case, the Mass matrix can be decomposed into blocks $\M_{ij}$ indexed by segments. Likewise, we index $\F$ by segments and note that $\F_j(s)$ can only be nonzero for $s\in \mathcal{S}_i$ when $i\leq j$. Further when propagating $\F_j$ beyond its segment, the transport equation \eqref{eq:Ftransport_app} simplifies to
\begin{align}
-\F_j(s)'  & = - \adT{\xxi(s)} \F_j(s) \quad s \notin \mathcal{S}_j \label{eq:unforced_diff_transport}
\end{align}
In this regard, we can apply our Transport Lemma in reverse  across segment $i$ to conclude that:
\[
\M_{ij} = \J_i(s_i)\T \F_j(s_i)
\]
for all $j>i$. We can then analytically solve \eqref{eq:unforced_diff_transport} across segment $i$ according to 
\[
\F_j(s_{i-1}) = \text{Ad}\T_{\Hom_{i, i-1}} \F_j(s_i)
\]
This reverse use of Lemma~\ref{lemma:transport} is what avoids needing to compute $\F_j$ and $\Pphi\T \F_j$ at each integration step/point along the length for $j>i$. 
Pointwise projection, whether of $\Pphi\T \G$ in \eqref{eq:M_alt_v1}, its analog in \cite{Matthew2026}, or $\Pphi\T\F$ in \eqref{eq:M_alt_v2}, costs $O(mnp)$. The segment-level collapse above replaces this cost with $O(n^2)$ cost for all off-diagonal terms in total. 
Putting these pieces together, we end up with a generalization of the CRBA as given in Algo.~\ref{alg:composite} with total complexity $O(n^2 + m p^2)$ in general, improving upon the $O(m n p)$ cost of the approach in \cite{Matthew2026} for $m>n$, which should always be the case in practice to fully capture the richness of the basis set.

\subsection{Method for $\C^\star$}
The approach for arriving at an analogous method for $\Cstar$ follows through the same strategy of considering cases wherein spatial sparsity for $\Pphi$ leads to simplified ODEs.  The more subtle term in this case comes from:
\[
\intL \left[( \adT{\V} \F)\T \Pphi \right]ds
\]
which is the transpose of integrating $(\ad{\V} \Pphi)\T \F$. In this case, when $i< j$, inverting the invocation of Lemma \ref{lemma:transport} allows us to transform:
\[
\int_{s_{i-1}}^{s_i} (\ad{\V} \Pphi_i)\T \F_j ds = \frac{\partial \V}{\partial \q_i}(s_i)\T \F_j(s_i)
\]
Apart from this difference, the development of an algorithm from the ODEs proceeds analogously and is given in Algo.~\ref{alg:Cstar}. 

\begin{algorithm}[t]
\caption{Efficient Coriolis for Segment-Local GVS}\label{alg:Cstar}
\begin{algorithmic}[1]      
\setlength{\itemsep}{2pt}  
\Procedure{Coriolis}{$\mathbf{q},\qd$}
  \State $\cMc(L) = \zero$
  \State $\cCc(L) = \zero$
  \State $\V(0) = \zero$
  \For{$i = 1,\dots,N$}
    \State $\J_i(s_{i-1}) = \zero$
    \State $\Hom_i(s_{i-1}) = \mathbf{I}$
    \State $\frac{\partial \V}{\partial \q_i}(s_{i-1}) = \zero$
    \State $\J_i' = \Pphi_i - \ad{\xxi} \J_i$ for $s:  s_{i-1}\uparrow s_i$ 
    \State $\Hom_i' = \Hom_i \hat{\xxi}$  for $s:  s_{i-1}\uparrow s_i$ 
    \State $\V' = \dot{\xxi} - \ad{\xxi} \V$ for $s:  s_{i-1}\uparrow s_i$ 
    \State $\frac{\partial \V}{\partial \q_i}' = \ad{\V} \Pphi_i - \ad{\xxi}  \frac{\partial \V}{\partial \q_i}$  for $s:  s_{i-1}\uparrow s_i$ 
  \EndFor

  \For{$i = N,\dots,1$}
    \State $\nu = i+1:N$
    \State $\C_{i, \nu} = \J_i(s_i)\T \Oomega_{\nu}(s_i)$
    \State $\C_{\nu, i}\T = \J_i(s_i)\T \Ppsi_{\nu}(s_i) + \frac{\partial \V}{\partial \q_i}(s_i)\T \F_{\nu}(s_i)$
    \State $\F_{\nu}(s_{i-1}) = \AdT{\Hom_i(s_i)^{-1}} \F_{\nu}(s_i)$
    \State $\Oomega_{\nu}(s_{i-1}) = \AdT{\Hom_i(s_i)^{-1}} \Oomega_{\nu}(s_i)$
    \State $\Ppsi_{\nu}(s_{i-1}) = \AdT{\Hom_i(s_i)^{-1}} \Ppsi_{\nu}(s_i)$
    
    \State $\F_i(s_i) = \Oomega_i(s_i) = \Ppsi_i(s_i)= \zero$  \vspace{1pt}
    
    \State $-\cMc' = \cM - \adT{\xxi}\cMc - \cMc \ad{\xxi}$ for $s: s_i \downarrow s_{i-1}$ \vspace{1pt}
    \State $-\cCc' = \cCstar  - \cM \ad{\V} - \adT{\xxi}\cCc - \cCc \ad{\xxi}$, $s: s_i \downarrow s_{i-1}$ \vspace{1pt}
    
    \State $-\F_i' = \cMc\Pphi_i - \adT{\xxi} \F_i$ for $s : s_i \downarrow s_{i-1}$ \vspace{1pt}
    
    \State $-\Oomega_i' = \cCc\Pphi_i + \cMc \ad{\V} \Pphi_i-\adT{\xxi} \Oomega_i$,  $s : s_i \downarrow s_{i-1}$ \vspace{1pt}
    \State $-\Ppsi_i' = \cCc\T\Pphi_i - \adT{\xxi} \Ppsi_i$ for $s : s_i \downarrow s_{i-1}$ \vspace{1pt}

    \State $\C_{ii} = \int_{s_{i-1}}^{s_i}[\Pphi_i\T \Oomega_i + (\Ppsi_i + \adT{\V}\F_i)\T \Pphi_i ]ds$ \vspace{1pt}
  \EndFor
\State \Return $\mathbf{C}$
\EndProcedure
\end{algorithmic}
\end{algorithm}

\section{Christoffel Consistency of (\ref{eq:Cdef})}
\label{ChristoffelCFromCqd}
We here show that (\ref{eq:Cdef}) is equivalent to the definition of $\mathbf{C}^\star$ from the Christoffel symbols. 
Starting with $\mathbf{c}$ computed from the Christoffel-consistent Coriolis matrix,
\begin{equation}
\begin{aligned}
   \label{eq:ith_element_c}
   \mathbf{c}=&\Cstar\dot{\mathbf{q}}\\
c_i=&\sum_{j=1}^n \mathbf{C}^\star_{ij}\dot{q}_j=\sum_{j=1}^n\left(\sum_{k=1}^n {\Gamma}_{ijk}\dot{q}_k\right)\dot{q}_j\\
=&\sum_{j=1}^n\sum_{k=1}^n {\Gamma}_{ijk}\dot{q}_k\dot{q}_j
\end{aligned}
\end{equation}
We now take the partial with respect to $\dot{\mathbf{q}}$. Noting that the Christoffel symbols
are not functions of $\dot{\mathbf{q}}$, 
\begin{equation}
    \label{eq: partial_cwrtqd_Kronecker}
    \frac{\partial {c}_i}{\partial\dot{{q}}_l}=\sum_{j,k=1}^n {\Gamma}_{ijk}(\delta_{jl}\dot{{q}}_k + \dot{{q}}_j \delta_{kl})
\end{equation}
where the Kronecker delta allows us to rewrite the summation in terms of its selected indices.
\begin{equation}
    \label{eq:KroneckerSelected}
    \frac{\partial {c}_i}{\partial\dot{{q}}_l} = \sum_{k=1}^n {\Gamma}_{ilk}\dot{{q}}_k + \sum_{j=1}^n {\Gamma}_{ijl}\dot{{q}}_j
\end{equation}
We can now make the observation that symmetry in the mass matrix implies that the Christoffel symbols are symmetric in their second and third indices. 
\begin{equation}
    \label{eq:ChristoffelIndices}
    {\Gamma}_{ijk} = {\Gamma}_{ikj}
\end{equation}
We can then combine the summations, noting that they are summed over the same boundary, and renaming $l$ back to $j$ for convention.
\begin{equation}
    \label{eq:2timesChristoffel}
    \frac{\partial {c}_i}{\partial\dot{{q}}_j} =2\sum_{k=1}^n {\Gamma}_{ijk}\dot{{q}}_k
\end{equation}
We can now recognize the summation on the right hand side as the $ij^\text{th}$ element of the Christoffel Consistent Coriolis matrix, $\mathbf{C}^\star$. 
Thus, we recover
\begin{equation}
    \Cstar_{ij}=\frac{1}{2}\frac{\partial {c}_i}{\partial\dot{{q}}_j} 
\end{equation}
which is the element-wise equivalent of (\ref{eq:Cdef}).

\section{Derivation of Computational Complexity}
\label{sec:complexity}

The approach from \cite{Renda2018} gives an $O(m n^2)$ algorithm for computing the mass matrix in the case of a PCS model. We review that approach and derive its complexity here. 

The $(i,j)$-th block of the mass matrix (for segment indices $i$ and $j$) is given as:
\begin{equation}
\M_{ij} = \sum_{k = \max(i,j)}^N \int_{s_{k-1}}^{s_k} \J_i\T\!(s) \,\cM\, \J_j(s) ds
\label{eq:MRenda}
\end{equation}
If we suppose $m$ total integration steps or quadrature points, then the cost of computing each integral is proportional to $m/N$.

Via symmetry of the mass matrix, we can restrict consideration to $j\ge i$ so $\max(i,j) = j$ above. The total cost of computing $\M$ via \eqref{eq:MRenda} is then proportional to:
\[
\sum_{i=1}^N \sum_{j = i}^N \sum_{k=j}^N \frac{m}{N}
\]
There are $O(N^3)$ combinations of $(i,j,k)$ in the sum, giving an asymptotic complexity of $O(N^2 m)$. Since $6 N = n$ for a PCS model, the complexity is equivalently $O(n^2 m)$.

\typeout{get arXiv to do 4 passes: Label(s) may have changed. Rerun}

\end{document}